\documentclass[10pt,letterpaper,twocolumn]{article}
\usepackage[T1]{fontenc}
\usepackage{newtxtext,helvet,courier}
\usepackage[letterpaper,left=.75in,right=.75in,top=.75in,textheight=9in,columnsep=.375in,footskip=27pt]{geometry}
\usepackage[hyphens]{url}
\usepackage{graphicx}
\usepackage{natbib}
\usepackage{caption}
\usepackage{amsmath,amssymb}
\usepackage{algorithm}
\usepackage{algpseudocode}
\usepackage{booktabs,array,colortbl}
\usepackage{xcolor}
\usepackage{hyperref}
\usepackage{bookmark}
\definecolor{crLink}{RGB}{24,71,119}
\hypersetup{
  pdftitle={Coupled Replay for Selective Inference After Agentic Data Analysis},
  pdfauthor={Meimei Zhang, Xinang Li, Lu Li, Chenliang Xu, Jinpeng Liu, Ximing Wen, Hong Lei, Xuejun Yao, Muyi Chen, Xuetao Zhang, Xuan Zhang},
  pdfsubject={Selective inference after agentic data analysis},
  pdfkeywords={data agents, selective inference, Monte Carlo testing, coupled replay},
  colorlinks=true,allcolors=crLink,bookmarksnumbered=true,bookmarksdepth=2,
  pdfdisplaydoctitle=true,pdfstartview=FitH
}
\setcitestyle{aysep={}}
\makeatletter
\renewcommand{\normalsize}{\@setfontsize\normalsize{10pt}{11pt}}
\renewcommand{\small}{\@setfontsize\small{9pt}{10pt}}
\renewcommand{\footnotesize}{\@setfontsize\footnotesize{9pt}{10pt}}
\renewcommand{\scriptsize}{\@setfontsize\scriptsize{7pt}{10pt}}
\renewcommand{\large}{\@setfontsize\large{11pt}{12pt}}
\renewcommand{\Large}{\@setfontsize\Large{12pt}{14pt}}
\renewcommand{\@listi}{\setlength{\leftmargin}{\leftmargini}}
\let\@listI\@listi
\renewcommand{\section}{\@startsection{section}{1}{0pt}
  {-2ex plus -.5ex minus -.2ex}{3pt plus 2pt minus 1pt}{\centering\Large\bfseries}}
\renewcommand{\subsection}{\@startsection{subsection}{2}{0pt}
  {-2ex plus -.5ex minus -.2ex}{3pt plus 2pt minus 1pt}{\raggedright\large\bfseries}}
\renewcommand{\paragraph}{\@startsection{paragraph}{4}{0pt}
  {-6pt plus -2pt minus -1pt}{-1em}{\normalsize\bfseries}}
\renewcommand{\maketitle}{%
  \twocolumn[{\centering
    \vbox to 186pt{%
      \vskip 0pt plus 1.5fil
      {\fontsize{19pt}{22pt}\selectfont\bfseries\@title\par}
      \vskip 16pt
      {\fontsize{12pt}{15pt}\selectfont\@author\par}
      \vskip 9pt
      {\small \textsuperscript{*}Equal contribution\qquad
       \textsuperscript{\textdagger}Corresponding author\par}
      \vskip 0pt plus 1fil
    }}]}
\makeatother
\renewenvironment{abstract}{%
  {\centering\bfseries Abstract\par}\vspace{.5ex}
  \setlength{\leftmargini}{10pt}\begin{quote}\small
}{\end{quote}\vskip 1ex}
\newtheorem{crprop}{Proposition}
\newtheorem{crthm}{Theorem}
\newtheorem{crlemma}{Lemma}
\newtheorem{crcor}{Corollary}
\newenvironment{proof}[1][Proof]{\par\noindent\textit{#1.}\enspace}
  {\unskip\nobreak\hfill\(\square\)\par}
\title{Coupled Replay for Selective Inference\\After Agentic Data Analysis}
\author{%
  Meimei Zhang\textsuperscript{*}\quad
  Xinang Li\textsuperscript{*}\quad
  Lu Li\quad Chenliang Xu\quad Jinpeng Liu\\[3pt]
  Ximing Wen\quad Hong Lei\quad Xuejun Yao\quad
  Muyi Chen\quad Xuetao Zhang\quad Xuan Zhang\textsuperscript{\textdagger}}

\begin{document}
\maketitle

\begin{abstract}
An independent permission check can make a data agent's chosen
comparison costly to reproduce without changing the null
distribution of the estimated effect given that choice.
We ask whether the original grant can improve test power
when replays request the same table at different steps.
Coupled Replay uses the exact grant probabilities in the log
to draw one threshold consistent with the first grant and gives each
replay access when its own cumulative access probability
reaches that threshold.
With exact conditional sampling and known importance
weights, we prove that the randomized rank of the observed
effect among runs selecting the same comparison yields
an exact selective test at any fixed budget.
At 65 replays per report on held-out QRData and DAEval
covariates with Gaussian outcomes, Coupled Replay gained
1.79--1.94 percentage points in estimated pooled power over
tuned controls that adjust grant odds.
For all three models, estimated power favored coupling with 0--5
grants in 65 separate diagnostic replays and favored the
controls with 17--65 grants.
\end{abstract}
\section{Introduction}
\label{sec:cr-intro}

Agents can use intermediate results to decide what to
investigate next \citep{zhang2026deepanalyze,fang2026developing}.
Suppose a data agent examining a retailer's sales records singles
out a rise in repeat purchases among long-standing customers. Before acting
on the finding, the retailer needs to know how surprising the
increase is given that the agent chose both the outcome and
the customer group after seeing the data.

Selective inference compares the observed effect with its
null distribution among runs that select the same comparison
\citep{fithian2014optimal}. The final program fixes the
comparison. Replaying the agent reveals how often that
choice recurs. One approach stratifies
datasets by the program's output and replays the agent
independently within each stratum \citep{gunsilius2026inference}.
When similar datasets favor the same selection, local Markov
chain proposals can yield more matches \citep{he2026pseudo}.

A permission check can make matches rare without changing
the answer. Imagine adding an
independent check that grants access to the purchase table
with probability $1/64$. A~denial rules out a match. Even with
access, the agent may report a different comparison. The check
divides every dataset's match probability by 64, preserving
the relative frequencies of datasets among matches.
Independent replay now needs 64 times as many runs per
match on average for the same conditional null distribution
(Section~\ref{sec:cr-target}).

In our study, the first request was most likely at step 2
with no prior summary checks and at step 11 with nine
(Section~\ref{sec:prelim-access}). Sharing randomness by step can thus
pair a request in one run with a check in another.

\begin{figure}[!t]
  \centering
  \includegraphics[width=\columnwidth]{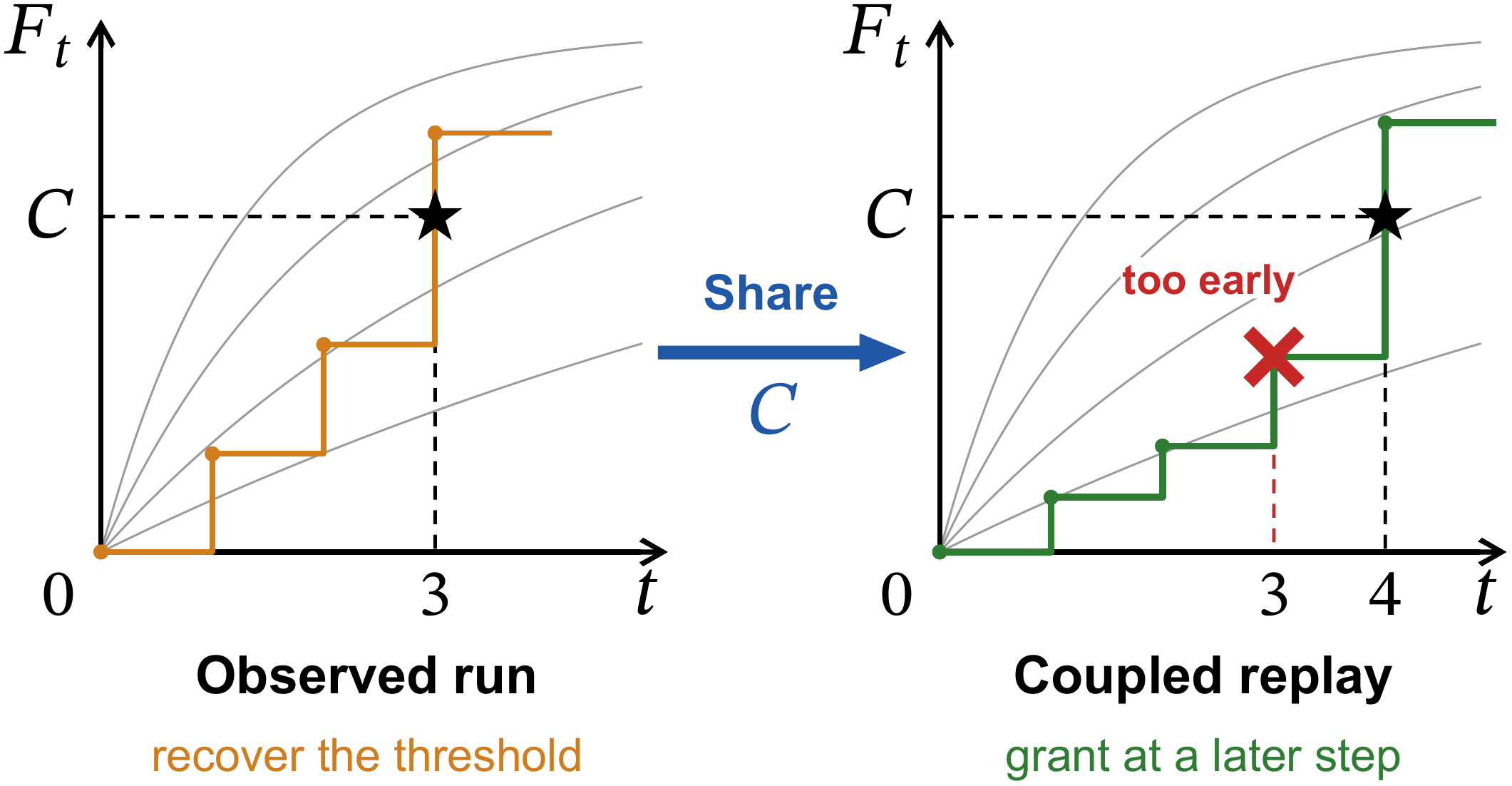}
  \caption{\textbf{One threshold, different grant times.}
  Stars mark the first step at which each run's cumulative
  access probability $F_t$ reaches $C$. In the replay, $F_3<C$
  (red cross). Gray curves show $F_t$ for constant per-step
  grant probabilities.}
  \label{fig:cr-teaser}
\end{figure}

How can the original grant guide a replay when the request
moves to a different step? \emph{Coupled Replay} grants access
when a run's cumulative access probability $F_t$ first reaches a
shared threshold $C$. In Figure~\ref{fig:cr-teaser}, the observed
grant at step 3 implies $F_2<C\leq F_3$. We recover these
bounds from the logged grant probabilities and draw $C$
uniformly between them. The replay reaches $C$ at step 4
and remains free to change its report.
Given the threshold, execution probabilities cancel from
the likelihood ratio, so we rank the observed effect among
matches using only data weights.

\begin{itemize}
\item \textbf{Rare matches limit the power of tests that see only fresh match indicators.}
If the match probability never exceeds $1/M$, a test valid
for every selection rule needs $\Omega(M)$ queries to keep
power a fixed margin above its level against a dominated
alternative, even with adaptive queries (Theorem~\ref{thm:cr-bit}).

\item \textbf{Coupled Replay gives an exact selective test at any fixed budget.}
With exact grant probabilities, exact conditional sampling
and known data weights, the randomized rank is uniform
under the null given the report and threshold. Power is
invariant to the cumulative grant probability when it is
the same on all paths without access and the chance of a
match after a grant depends only on the data
(Theorem~\ref{thm:cr-valid}).

\item \textbf{The estimated power gain changes sign across access frequencies.}
We tested three backbones on Gaussian outcomes with
held-out QRData and DAEval covariates. We used development
data to choose between two controls that adjust grant odds.
At 65 replays per report, Coupled Replay gained 1.79--1.94
percentage points in pooled power over the selected control. Only the pooled
95\% interval for DeepAnalyze-8B excluded zero. Grouping
reports by grants in 65 separate diagnostic replays revealed
gains of 5.66--11.35 points with no grants and losses of
3.29--4.88 points with 17--65 grants
(Table~\ref{tab:cr-strata}).
\end{itemize}
\section{Preliminary Study}
\label{sec:prelim-access}

A data agent reported an increase in repeat purchases among
long-standing customers. If 128 independent replays yield no
matching report, how likely is it that they all failed to reach
the purchase table?

We replayed the analysis on fresh null datasets and tracked
the first request for the table, the first grant of access, and
the final report. The executor could deny the request, and
even after a grant, the agent could report a different
comparison using the same table.

\begin{figure}[!t]
  \centering
  \includegraphics[width=\columnwidth]{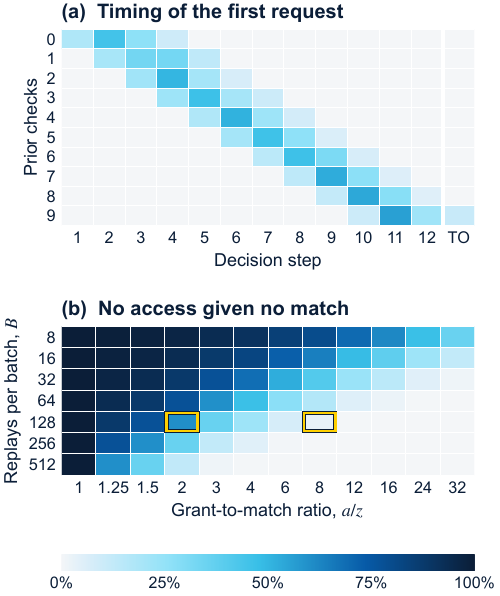}
  \caption{\textbf{Access in independent null replays.}
  (a) We normalize each row to sum to one, including TO
  (no request by step 12). (b) Boxes mark the probability
  of no access given no match at $B=128$ for $a/z=2$ and $8$.}
  \label{fig:prelim-access}
\end{figure}

\paragraph{The first request shifted with the history.}
We grouped runs by the number $k$ of checks triggered by the sales
summary. Figure~\ref{fig:prelim-access}(a) shows that the most likely step
for the first request was $k+2$ in all ten groups. With no prior checks,
the peak was at step 2 (45.5\%). With nine checks, it shifted to
step 11 (56.0\%), and the probability of reaching the 12-step limit
without a request was 11.5\%. Requests fell within steps 1--4 in
the first group and steps 10--12 in the second. No single
decision step could align the first request across these two
groups, even when both runs reached the table.

\paragraph{Why did an entire batch fail to match?}
Let $a$ be the probability of access and $z$ the probability of
reporting the target comparison in a single replay. Since a match requires
access, $z/a$ is the match probability given access. For a batch of
$B$ independent replays, let $N_A$ count runs with access and $N_H$
count matches. Figure~\ref{fig:prelim-access}(b) plots the conditional
probability \mbox{$\Pr(N_A=0\mid N_H=0)$} against $B$ and $a/z$.
Under independent replay, the probability of no access is
$(1-a)^B$ and that of no match is $(1-z)^B$. A batch without
access cannot contain a match. The conditional probability
is therefore $[(1-a)/(1-z)]^B$.

At $B=128$, the probability of no access given no match was
60.2\% for $a/z=2$ and 2.9\% for $a/z=8$. In the first setting,
most batches with no match never reached the table. In the
second, almost all reached it at least once.

At fixed $a$ and $z$, doubling the budget squares this
conditional probability. For $a/z=2$, it fell from 60.2\% at
128 replays to 36.3\% at 256. At the larger budget, most
batches without a match had reached the table.

\paragraph{Implication for replay.}
The observed grant can guide access
while the timing of the request and the final comparison
remain free to vary across replays.

\section{Method}
\label{sec:cr-method}

\begin{figure*}[t]
  \centering
  \includegraphics[width=\textwidth]{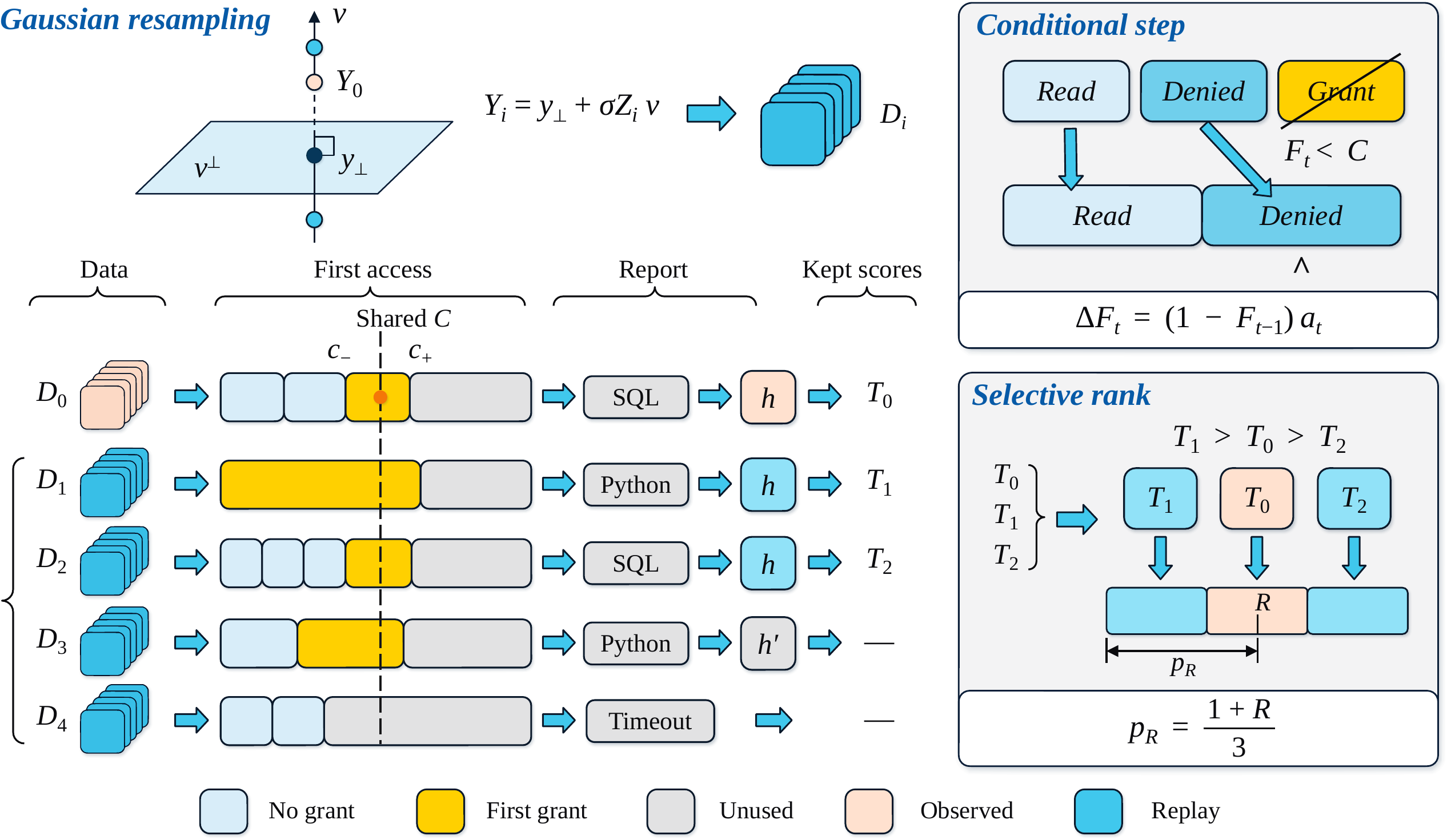}
  \caption{\textbf{Coupled replay with Gaussian null draws.}
  Each replay holds the residual $y_\perp$ fixed, resamples along $v$, and uses the same
  draw $C\sim\mathrm{Unif}((c_-,c_+])$. While $F_t<C$, the controller samples a
  no-grant transition (the caret marks a denial). It grants access at the
  first step with $F_t\ge C$.
  Only $D_0,D_1,D_2$ yield $h$. With $G=P_0$ they have equal weight, so
  $T_1>T_0>T_2$ gives $p_R=(1+R)/3$ for an independent $R\sim\mathrm{Unif}(0,1)$.}
  \label{fig:coupled-replay}
\end{figure*}

Testing the reported increase requires accounting for how the agent
chose the comparison. \emph{Coupled replay} recovers a random threshold
from the observed access. Each replay uses it to decide whether and when
to open the table. We rank the observed effect among runs that report
the same comparison.

\subsection{Selective Inference with Rare Access Events}
\label{sec:cr-target}

A run on data $D$ produces a log $\ell$ and report $H=H(D,\ell)$.
Denote the observed run by $(D_0,\ell_0)$ and its report by $H_0=h$.
Before deployment, fix the matching rule and a prerequisite for each
report. In this example, two programs match if they agree on the
cohort membership vector in a fixed customer order, the outcome,
contrast, direction, and test rule. We recompute the effect on each
dataset. The executor requires a credential for the purchase table.
The first grant of that credential defines access.

For each candidate $h$, let $P_0$ be the null data law conditional on
nuisance information before selection. Fix a real score $T(D)$ with
larger values favoring the reported direction. We seek a test of level
$\alpha\in(0,1)$ given $H=h$ \citep{fithian2014optimal}. Write
$s_h(D)=\Pr(H=h\mid D)$ and assume $z=\mathbb E_0[s_h(D)]>0$,
where $\mathbb E_0$ averages over $D\sim P_0$. The selected null tail is
\begin{equation}
  p_\infty(x)=\frac{\mathbb E_0[s_h(D)\,\mathbf 1\{T(D)\ge x\}]}{z}.
  \label{eq:cr-tail}
\end{equation}
Black-box replay \citep{gunsilius2026inference} counts matches across
all programs that yield $h$. Estimating $s_h$ this way is costly when
matches are rare \citep{he2026pseudo}.

Consider two agents with $s_h(D)=q(D)/M$, where $q(D)\in[0,1]$ and $M\ge1$.
One opens the table with probability $1/M$ and then reports $h$ with probability
$q(D)$. The other always opens it and reports $h$ with probability $q(D)/M$.
Their match indicators have identical laws on every dataset. The factor $1/M$ cancels
in \eqref{eq:cr-tail}, yet independent null replays need
$M/\mathbb E_0[q(D)]$ runs per match on average. Sharing the access draw
from a run reporting $h$ raises the first agent's match probability to $q(D)$
and leaves the second's at $q(D)/M$.

\subsection{Coupling Adaptive Access Times}
\label{sec:cr-threshold}

A new sales summary can shift the request for individual records to a
different step. Inspired by shared random time changes \citep{rathinam2010efficient},
we align runs by cumulative access probability.

\paragraph{Local access probabilities.}
Fix the task, policy, permissions, environment dynamics, and decision limit
$t_{\max}$. Before access, $a_t$ is the probability of a grant at step $t$
given the data and full history, including any observations
retrieved from memory \citep{jiang2026lism}. The controller
must provide $a_t$ exactly and sample the action and tool response jointly
given each branch of positive probability.
A failed request belongs to the no-access branch
(Appendix~\ref{app:cr-protocol}).

\paragraph{Recovering the threshold.}
Log each $a_t$ through first access. Starting at $F_0=0$, allocate a fraction
$a_t$ of the remaining interval to step $t$,
\begin{equation}
  F_t=F_{t-1}+(1-F_{t-1})a_t .
  \label{eq:cr-update}
\end{equation}
The boundaries depend on the realized history. At first access $\tau$
in $\ell_0$, set $c_-=F^{(0)}_{\tau-1}$ and $c_+=F^{(0)}_\tau$, where
$(0)$ indexes the observed run. Retain that run and draw once
\begin{equation}
  C\mid D_0,\ell_0\ \sim\ \operatorname{Unif}((c_-,c_+]).
  \label{eq:cr-posterior}
\end{equation}

In a forward run with a uniform threshold, step $t$ covers
a fraction $a_t$ of the remaining interval. Once access is
granted, the policy stops using $C$, so later actions reveal
nothing further about its position (Appendix~\ref{app:cr-law}).

\paragraph{Replaying with $C$.}
For each dataset, reset the workspace, including persistent tool
state \citep{zhang2026trustworthy}, and restart \eqref{eq:cr-update} at zero.
While $F_t<C$, sample transitions conditional on no access.
At the first $F_t\ge C$, sample one conditional on access,
then resume the original policy. Each transition updates the history once. Access is impossible
at $a_t=0$ and certain at $a_t=1$. Run the agent to termination
within $t_{\max}$ steps. Access permits a match but leaves the agent free
to change its report. In Figure~\ref{fig:coupled-replay}, the agent reports
$h'$ after access on $D_3$ but times out before access on $D_4$.
Algorithm~\ref{alg:cr} needs neither lookahead nor $M$.

For access probabilities $(0.01,0)$ on the original data
and $(0,0.01)$ on a replay, the observed grant implies
$C\le0.01$. The replay then gains access at step two with
certainty. Sharing one independent draw per step would
give only a $1\%$ chance (Appendix~\ref{app:cr-overlap}).

\subsection{Exact Inference with Coupled Replay}
\label{sec:cr-rank}

Fix a budget $B\ge1$ and proposal $G$ using only $h$ and the null
conditioning information. Require $P_0\ll G$ with known $r=dP_0/dG$
and $0<r(D_0)<\infty$. For $G=P_0$, $r=1$ (Appendix~\ref{app:cr-gauss}).
Given these inputs, draw $D_1,\ldots,D_B$ i.i.d.\ from $G$ independently
of the original run and $C$. Run the policy once per draw with shared $C$
and fresh randomness for all other draws. Write $H_i$ for the resulting reports.

Following the importance sampling correction of \citet{harrison2012conservative},
include the observed run in the rank. For $i=0,\ldots,B$, use
\begin{equation}
  W_i=r(D_i)\,\mathbf 1\{H_i=h\},\qquad T_i=T(D_i).
  \label{eq:cr-weight}
\end{equation}
Only scores with positive weight enter the test. Draw an independent
$R\sim\operatorname{Unif}(0,1)$ and compute
\begin{equation}
  p_R=\frac{\sum_{i:T_i>T_0}W_i+R\sum_{i:T_i=T_0}W_i}
                 {\sum_{i=0}^B W_i}.
  \label{eq:cr-p}
\end{equation}
Reject if $p_R\le\alpha$. Since $W_0>0$, the rank is defined
even if all replay weights vanish, in which case $p_R=R$.

\begin{algorithm}[!t]
\caption{Coupled replay for one required access}
\label{alg:cr}
\begin{algorithmic}[1]
\Require $D_0,\ell_0$, controller, report rule, $r,G,B,\alpha$
\State $H_0\gets H(D_0,\ell_0)$ and $h\gets H_0$
\State Locate the first grant $\tau$ for $h$ in $\ell_0$
\State Compute $c_-,c_+$ through step $\tau$ by \eqref{eq:cr-update}
\State Draw $C$ once by \eqref{eq:cr-posterior}
\For{$i=1,\ldots,B$}
  \State Draw $D_i\sim G$, reset state, start log $\ell_i$
  \State $F\gets0$ and $\mathit{pending}\gets\mathrm{true}$
  \For{$t=1,\ldots,t_{\max}$}
    \If{the run has terminated}
      \State \textbf{break}
    \EndIf
    \If{$\mathit{pending}$}
      \State Read $a_t$ at the current history
      \State $F\gets F+(1-F)a_t$
      \State $b\gets\mathbf 1\{F\ge C\}$
      \State Draw $w$ from \eqref{eq:cr-branch} given $b$
      \State $\mathit{pending}\gets (b=0)$
    \Else
      \State Draw $w$ from the original policy
    \EndIf
    \State Apply $w$ and append it to the log $\ell_i$
  \EndFor
  \State $H_i\gets H(D_i,\ell_i)$
\EndFor
\State Compute \eqref{eq:cr-weight} for rows $0,\ldots,B$
\State Draw $R\sim\operatorname{Unif}(0,1)$ independently
\State \Return $p_R$ from \eqref{eq:cr-p} and $\mathbf 1\{p_R\le\alpha\}$
\end{algorithmic}
\end{algorithm}

\subsection{Theoretical Analysis}
\label{sec:cr-theory}

Let $A$ be the last boundary in \eqref{eq:cr-update} along
a path that follows the no-access branch until termination.
If a grant becomes certain, set $A=1$. Access occurs
exactly when $C\le A$.

\begin{crthm}[Selective validity and rare access]\label{thm:cr-valid}
Fix $B$ and $G$ as in Section~\ref{sec:cr-rank}. With exact
transition sampling, $p_R$ is uniform on $[0,1]$ under $P_0$
conditional on $H_0=h$ and $C$.

If $A=1/M$ on every such path and a grant leads to $h$
with probability $q(D)$ at every eligible history, then
power given $H_0=h$ is independent of $M$ for fixed $q$,
$T$ and data laws.
\end{crthm}

\paragraph{Proof sketch.}
At fixed $C$, the execution kernel cancels in the density
ratio of the selected original to a replay. After shuffling,
each row is the original with probability proportional to
its weight. Randomizing within ties gives a uniform rank.
When $A=1/M$, selection implies $C\le1/M$. Every replay
then obtains access and matches with probability $q(D)$.
The factor $1/M$ cancels from the selected data law, so
the rank distribution stays fixed
(Appendix~\ref{app:cr-rank}).

For $G=P_0$, coupling raises the match probability from
$\mathbb E_0[q(D)]/M$ to $\mathbb E_0[q(D)]$.
Appendices~\ref{app:cr-rank-power}--\ref{app:cr-controls}
analyze power under varying access rates, binary feedback
and direct control over grants.\par
\definecolor{crTint}{RGB}{230,241,249}
\newcolumntype{J}[1]{wl{\dimexpr#1\linewidth-2\tabcolsep\relax}}
\newcolumntype{K}[1]{wr{\dimexpr#1\linewidth-2\tabcolsep\relax}}

\begin{table*}[t]
\centering
\small
\renewcommand{\arraystretch}{1.18}
\setlength{\tabcolsep}{5pt}
\begin{tabular}{J{.24}*{8}{K{.095}}}
\toprule
 & \multicolumn{5}{c}{\textbf{One grant} \quad $\epsilon=0.8$}
 & \multicolumn{3}{c}{\textbf{Three grants} \quad $M=4$ per stage} \\
\cmidrule(lr){2-6}\cmidrule(lr){7-9}
Method & $M=1$ & $M=4$ & $M=16$ & $M=64$ & $M=256$
 & $\epsilon=0$ & $\epsilon=0.4$ & $\epsilon=0.8$ \\
\midrule
Independent (null) & 24.53 & 11.87 & 7.02 & 5.55 & 5.12 & 5.54\rlap{$^{\dagger}$} & 5.54\rlap{$^{\dagger}$} & 5.54\rlap{$^{\dagger}$} \\
Independent (mixture) & 34.75 & 27.28 & 14.62 & 8.11 & 5.76 & 7.80 & 7.80 & 7.80 \\
Independent (tail) & 34.54 & 27.07 & 14.14 & 7.88 & 5.72 & 7.74\rlap{$^{\dagger}$} & 7.74\rlap{$^{\dagger}$} & 7.74\rlap{$^{\dagger}$} \\
Shared seed & \textbf{35.31} & 21.42 & 14.58 & 13.24 & 12.61 & 11.67 & 11.67 & 11.82 \\
Odds (best of seven) & 34.75 & \textbf{32.84} & 32.22 & 32.27 & 32.39 & 30.80 & 30.33 & 28.97 \\
\rowcolor{crTint}
\textbf{Coupled Replay} & 34.75 & 32.70 & \textbf{32.31} & \textbf{32.31} & \textbf{32.66} & \textbf{34.49} & \textbf{32.07} & \textbf{29.69} \\
\midrule
Timing oracle & 34.56 & 33.12 & 32.90 & 33.12 & 33.17 & 34.49 & 33.47 & 28.97 \\
\bottomrule
\end{tabular}
\caption{\textbf{Selective power (\%) with 65 replays at $\alpha=0.05$.}
Each stage grants access with probability $1/M$. Each setting uses 30,000 selected runs for one grant and 20,000 for three.
$^{\dagger}$Supplementary estimates share access probability $1/64$ across amplitudes.
Bold marks the best non-oracle result. Odds maximizes mean power over seven multipliers.}
\label{tab:cr-power}
\end{table*}

\begin{table*}[t]
\centering
\small
\renewcommand{\arraystretch}{1.18}
\setlength{\tabcolsep}{4pt}
\begin{tabular}{J{.207}J{.16}*{4}{K{.085}}K{.10}K{.193}}
\toprule
 & & \multicolumn{2}{c}{\textbf{Control} (\%)}
 & \multicolumn{2}{c}{\textbf{Coupled Replay} (\%)}
 & \multicolumn{2}{c}{\textbf{Power difference} (pp)} \\
\cmidrule(lr){3-4}\cmidrule(lr){5-6}\cmidrule(lr){7-8}
Setting & Control & Size & Power & Size & Power & $\Delta$ & 95\% MC interval \\
\midrule
One grant & Indep. mixture & 5.04 & 8.11 & 5.05 & 32.31 & $+24.201$ & $[23.722, 24.680]$ \\
 & Shared seed & 5.15 & 13.24 & 5.05 & 32.31 & $+19.069$ & $[18.561, 19.577]$ \\
 & Odds, $\kappa=256$ & 5.01 & 32.27 & 5.05 & 32.31 & $+0.037$ & $[-0.196, 0.271]$ \\
\midrule
Three, $\epsilon=0.0$ & Odds, $\kappa=8$ & 4.85 & 30.80 & 4.88 & 34.49 & $+3.690$ & $[3.320, 4.061]$ \\
Three, $\epsilon=0.4$ & Odds, $\kappa=8$ & 4.88 & 30.33 & 4.95 & 32.07 & $+1.738$ & $[1.355, 2.121]$ \\
Three, $\epsilon=0.8$ & Odds, $\kappa=8$ & 4.81 & 28.97 & 4.94 & 29.69 & $+0.719$ & $[0.323, 1.116]$ \\
\midrule
Timing insensitive to $Z$ & Shared seed & 5.09 & 35.28 & 5.00 & 32.73 & $-2.545$ & $[-2.849, -2.241]$ \\
Score-dependent access & Odds, $\kappa=512$ & 5.00 & 20.98 & 4.83 & 16.79 & $-4.188$ & $[-4.495, -3.881]$ \\
\bottomrule
\end{tabular}
\caption{\textbf{Calibration and paired power differences.}
Size is the selective Type~I error at 5\%. The first two blocks have joint access probability $1/64$.
The final two rows make timing nearly independent of $Z$ and reduce access
by a factor of 16 for $Z<1.9$, respectively. $\Delta$ subtracts control power from Coupled Replay
power before rounding. Monte Carlo intervals are pointwise, without adjustment for the seven multipliers.}
\label{tab:cr-contrasts}
\end{table*}

\begin{table*}[t]
\centering
\small
\renewcommand{\arraystretch}{1.15}
\setlength{\tabcolsep}{3.2pt}
\begin{tabular}{J{.16}J{.21}*{9}{K{.07}}}
\toprule
 & & \multicolumn{3}{c}{\textbf{Qwen2.5-7B-Instruct}}
   & \multicolumn{3}{c}{\textbf{Qwen3-4B-Instruct-2507}}
   & \multicolumn{3}{c}{\textbf{DeepAnalyze-8B}} \\
\cmidrule(lr){3-5}\cmidrule(lr){6-8}\cmidrule(lr){9-11}
Required input & Method
 & Size & Power$\uparrow$ & Empty$\downarrow$ & Size & Power$\uparrow$ & Empty$\downarrow$ & Size & Power$\uparrow$ & Empty$\downarrow$ \\
\midrule
Final report & Independent (null) & 5.27 & 9.40 & 47.72 & 4.26 & 9.40 & 39.22 & 4.30\rlap{$^{\ddagger}$} & 8.67 & 48.56 \\
 & Independent (mixture) & 4.74 & 17.53 & 35.27 & 4.45 & 15.31 & 35.34 & 4.64 & 21.10 & 40.26 \\
 & Independent (tail) & 5.21 & 12.66 & 36.51 & 4.33 & 13.49 & 36.04 & 4.57 & 18.21 & 36.42 \\
 & Stratified (plug-in) & 10.83 & 18.26 & 35.27 & 11.05 & 19.08 & 39.22 & 10.42 & 22.68 & 43.13 \\
 & Stratified (upper limit) & 1.99 & 4.15 & 35.27 & 1.89 & 5.30 & 39.22 & 1.49 & 9.27 & 43.13 \\
 & Serial PM & 4.93 & 9.91 & 36.10 & 5.18 & 10.20 & 36.75 & 4.49 & 13.19 & 40.89 \\
\midrule
Random tape & Serial CPM & 4.99 & 14.54 & 5.81 & 5.21 & 15.95 & 3.89 & 5.91 & 22.86 & 5.43 \\
 & Shared seed & 5.55 & 16.52 & 1.66 & 4.94 & 17.53 & 2.12 & 5.04 & 24.80 & 3.19 \\
\midrule
Saved prefix & Two continuations & 5.01 & 11.56 & 38.17 & 4.58 & 11.96 & 37.10 & 4.54 & 15.63 & 42.81 \\
\midrule
Grant probabilities & Fixed odds & 4.30 & 20.91 & 2.07 & 4.77 & 25.30 & 2.12 & 4.43 & 32.24 & 1.60 \\
 & Learned odds & 6.10 & 23.18 & 0.41 & 5.73 & 26.48 & 1.41 & 5.89 & 33.88 & 1.92 \\
\rowcolor{crTint}
 & \textbf{Coupled Replay} & 4.80 & \textbf{24.99} & 0.83 & 5.42 & \textbf{27.09} & 1.06 & 5.53 & \textbf{35.82} & 1.28 \\
\bottomrule
\end{tabular}
\caption{\textbf{Agent tests with 65 replays (\%).}
We pool held-out QRData-Verified and DAEval-Verified sources.
Size uses eligible null reports. Power and the fraction of batches without a new match (Empty) use positive effects.
$^{\ddagger}$For the unit-weight test with $n_0=403$ and no ties, the adjacent attainable rates round to 4.29\% and 4.31\%.}
\label{tab:cr-agents}
\end{table*}
\begin{table*}[t]
\centering
\small
\renewcommand{\arraystretch}{1.16}
\setlength{\tabcolsep}{3pt}
\begin{tabular}{J{.22}*{4}{K{.076}}*{3}{K{.078}}*{2}{K{.08}}K{.082}}
\toprule
 & \multicolumn{4}{c}{\textbf{Published accuracy} (\%)}
 & \multicolumn{3}{c}{\textbf{Published DataSciBench}}
 & \multicolumn{3}{c}{\textbf{Coupled Replay power} (\%)} \\
\cmidrule(lr){2-5}\cmidrule(lr){6-8}\cmidrule(lr){9-11}
Backbone & QRData & DAEval & Easy & Hard & Success & Compl. & Score
 & QRData & DAEval & DABstep \\
\midrule
Qwen2.5-7B-Instruct & 35.04 & 50.56 & 47.22 & 2.38 & 43.83 & 50.74 & 45.99 & 26.13 & 23.84 & 14.29 \\
Qwen3-4B-Instruct-2507 &  &  &  &  &  &  &  & 32.50 & 22.01 & 32.88 \\
DeepAnalyze-8B &  &  & 70.83 & 32.80 & 59.91 & 66.24 & 61.11 & 36.92 & 34.67 & 38.59 \\
\bottomrule
\end{tabular}
\caption{\textbf{Task scores and Coupled Replay power by source.}
QRData and DAEval use verified splits. Easy and Hard denote the two DABstep splits.
Accuracy follows \citet[Table~2]{nie2026dsgym} for CodeAct and
\citet[Table~3]{zhang2026deepanalyze} for DeepAnalyze. DataSciBench rates (\%) and scores
follow \citet[Table~1]{zhang2026deepanalyze}. Power uses 65 replays for each report with a positive signed effect. Blank cells lack a matching published score.}
\label{tab:cr-backbones}
\end{table*}

\begin{table*}[!t]
\centering
\small
\renewcommand{\arraystretch}{1.12}
\setlength{\tabcolsep}{3pt}
\begin{tabular}{J{.157}J{.107}*{3}{K{.048}}*{2}{K{.073}}K{.073}K{.151}*{2}{K{.073}}K{.076}}
\toprule
& & \multicolumn{3}{c}{\textbf{Reports}}
& \multicolumn{2}{c}{\textbf{Positive} (\%)}
& \multicolumn{2}{c}{\textbf{Paired gain} (pp)}
& \multicolumn{2}{c}{\textbf{Exact} (\%)} & \\
\cmidrule(lr){3-5}\cmidrule(lr){6-7}\cmidrule(lr){8-9}\cmidrule(lr){10-11}
Backbone & Grants & $n_0$ & $n_+$ & $n_\star$ & Odds & Ours & $\Delta$ & 95\% CI & Odds & Ours & Shift \\
\midrule
Qwen2.5-7B & 0 & 48 & 37 & 11 & 14.29 & 20.18 & $+5.89$ & $[1.39,\,10.36]$ & 29.17 & 30.54 & 61.22 \\
 & 1--5 & 115 & 78 & 28 & 19.00 & 23.87 & $+4.87$ & $[1.82,\,8.64]$ & 22.73 & 26.07 & 51.49 \\
 & 6--16 & 131 & 86 & 26 & 22.65 & 22.31 & $-0.34$ & $[-3.84,\,2.79]$ & 24.23 & 21.36 & 42.47 \\
 & 17--65 & 57 & 40 & 14 & 40.66 & 37.37 & $-3.29$ & $[-8.03,\,-0.39]$ & 44.40 & 42.86 & 31.98 \\
\rowcolor{crTint}
 & \textbf{Pooled} & 351 & 241 & 79 & 23.18 & 24.99 & $+1.81$ & $[-0.01,\,3.78]$ & 27.96 & 28.12 & 46.60 \\
 & DABstep & 13 & 7 & 3 & 15.00 & 14.29 & $-0.71$ &  & 33.33 & 33.33 & 46.63 \\
\midrule
Qwen3-4B & 0 & 53 & 36 & 13 & 15.58 & 21.23 & $+5.66$ & $[-3.58,\,14.83]$ & 15.38 & 15.38 & 61.59 \\
 & 1--5 & 124 & 93 & 45 & 31.36 & 36.51 & $+5.15$ & $[0.80,\,10.30]$ & 36.10 & 40.34 & 50.82 \\
 & 6--16 & 116 & 86 & 35 & 19.80 & 21.52 & $+1.72$ & $[-1.91,\,5.37]$ & 30.43 & 30.09 & 40.91 \\
 & 17--65 & 78 & 68 & 33 & 29.11 & 24.34 & $-4.77$ & $[-11.68,\,1.62]$ & 27.05 & 25.52 & 33.09 \\
\rowcolor{crTint}
 & \textbf{Pooled} & 371 & 283 & 126 & 25.30 & 27.09 & $+1.79$ & $[-0.67,\,4.21]$ & 30.02 & 31.04 & 44.93 \\
 & DABstep & 11 & 11 & 4 & 25.61 & 32.88 & $+7.27$ &  & 45.42 & 67.30 & 46.77 \\
\midrule
DeepAnalyze-8B & 0 & 65 & 54 & 35 & 24.93 & 36.29 & $+11.35$ & $[2.96,\,21.32]$ & 23.81 & 31.61 & 60.76 \\
 & 1--5 & 139 & 114 & 55 & 33.61 & 35.65 & $+2.04$ & $[-0.79,\,5.47]$ & 37.19 & 36.47 & 50.81 \\
 & 6--16 & 127 & 94 & 48 & 37.09 & 37.21 & $+0.13$ & $[-3.12,\,3.15]$ & 44.95 & 44.83 & 42.58 \\
 & 17--65 & 72 & 51 & 25 & 38.01 & 33.13 & $-4.88$ & $[-8.47,\,-1.23]$ & 51.44 & 45.39 & 32.39 \\
\rowcolor{crTint}
 & \textbf{Pooled} & 403 & 313 & 163 & 33.88 & 35.82 & $+1.94$ & $[0.05,\,4.05]$ & 38.79 & 39.25 & 47.06 \\
 & DABstep & 13 & 13 & 7 & 30.20 & 38.59 & $+8.38$ &  & 27.12 & 31.95 & 44.02 \\
\bottomrule
\end{tabular}
\caption{\textbf{Power by access frequency at $B=65$.}
A separate batch of 65 mixture replays defines the strata. Counts cover eligible null reports ($n_0$),
positive effects ($n_+$) and exact contrasts ($n_\star$).
$\Delta$ subtracts development-selected odds power (learned, fixed, learned) from Coupled Replay power on positive effects before rounding.
Intervals use 2,000 paired source resamples, excluding DABstep.
Shift is the percentage of paired grants with a change in first grant time.}
\label{tab:cr-strata}

\par\medskip
\renewcommand{\arraystretch}{1.13}
\setlength{\tabcolsep}{3pt}
\begin{tabular}{J{.16}J{.18}*{3}{K{.085}}K{.055}*{2}{K{.075}}*{2}{K{.10}}}
\toprule
& & \multicolumn{3}{c}{\textbf{65 replays} (\%)}
  & \multicolumn{5}{c}{\textbf{Matched development time}} \\
\cmidrule(lr){3-5}\cmidrule(lr){6-10}
Backbone & Method & Access & Match & Yield & $B$ & Size & Power & s/test & s/match \\
\midrule
Qwen2.5-7B & Indep. mixture & 13.01 & 29.49 & 8.80 & 72 & 4.68 & 18.07 & 469.3 & 169.89 \\
 & Selected odds & 74.06 & 25.36 & 11.64 & 62 & 6.28 & 22.95 & 471.9 & 40.53 \\
\rowcolor{crTint}
 & \textbf{Coupled Replay} & 81.35 & 26.16 & 12.55 & 65 & 4.80 & 24.99 & 459.6 & 33.22 \\
\midrule
Qwen3-4B & Indep. mixture & 14.66 & 23.92 & 9.03 & 70 & 4.37 & 15.69 & 322.1 & 131.23 \\
 & Selected odds & 67.60 & 24.34 & 14.92 & 64 & 4.96 & 25.22 & 306.0 & 29.05 \\
\rowcolor{crTint}
 & \textbf{Coupled Replay} & 81.28 & 26.70 & 15.97 & 65 & 5.42 & 27.09 & 309.3 & 21.93 \\
\midrule
DeepAnalyze-8B & Indep. mixture & 12.49 & 25.85 & 13.76 & 73 & 4.28 & 21.72 & 554.7 & 235.30 \\
 & Selected odds & 73.95 & 23.95 & 22.09 & 61 & 5.70 & 33.57 & 540.6 & 50.04 \\
\rowcolor{crTint}
 & \textbf{Coupled Replay} & 81.00 & 25.86 & 23.36 & 65 & 5.53 & 35.82 & 555.7 & 40.81 \\
\bottomrule
\end{tabular}
\caption{\textbf{Detection and runtime on held-out sources.}
Access counts grants per replay and Match counts matches per grant for positive effects.
Yield counts correctly directed rejections per alternative attempt.
Matching the development time of 65 coupled replays gives budget $B$.
We report size and power (\%) and seconds per test and per new match (Appendix~\ref{app:cr-agent-cost}).}
\label{tab:cr-budget}
\end{table*}
\section{Experiments}
\label{sec:cr-experiments}

\subsection{Experimental Setup}
\label{sec:cr-setup}

\noindent\textbf{Benchmarks and metrics.}
We measure selective Type~I error and power at $\alpha=0.05$
in simulations with one and three required grants
(Appendix~\ref{app:cr-perturb}). The agent evaluation pairs
real covariates from QRData-Verified, DAEval-Verified and DABstep
\citep{nie2026dsgym,egg2025dabstep} with Gaussian outcomes.
We record access rates, match rates given access and the
fraction of batches without a match. We report accuracy on
the original questions separately from table access~\citep[cf.][]{chen2026hidden}.

\smallskip
\noindent\textbf{Comparison protocol.}
For each selected report, all methods start from the same
original execution and receive $B=65$ additional runs.
Baselines include independent and stratified replay
\citep{gunsilius2026inference}, pseudo-marginal rank tests
\citep{he2026pseudo,besag1989generalized} and shared seeds
\citep{glasserman1992common}. Two controls use the same grant
probabilities as Coupled Replay to adjust access odds with
a fixed multiplier and a learned proposal
\citep{zhao2024twisted}, respectively. We compare power
across access frequencies~\citep[cf.][]{ye2026workflows}.

\smallskip
\noindent\textbf{Backbones and implementation.}
The agent protocol uses Qwen2.5-7B-Instruct,
Qwen3-4B-Instruct-2507 \citep{nie2026dsgym} and DeepAnalyze-8B
\citep{zhang2026deepanalyze}. We keep the deployed policy
fixed \citep[cf.\ on-policy updates in][]{fang2026cord,li2026teacherdirection}
and cap each run at 12 decisions.
We use BF16 on one 80\,GB A100
(Appendix~\ref{app:cr-experiments}).

\subsection{Power under Rare Access}
\label{sec:cr-results}

\noindent\textbf{Separating access from selection.}
In the simulator, a score $Z\sim\mathcal N(\delta,1)$ and an
independent fair bit $X$ determine the probability $q(Z,X)$
of reporting $h$ after access. We use $\delta=0$ for size
and $\delta=1.5$ for power. The score also shifts the time
of the first grant. At each step a fresh random sign perturbs
the grant probability by an amount controlled by $\epsilon$
(Appendix~\ref{app:cr-perturb}). Averaging over these signs
gives access probability $1/M$ at every score. Varying $M$
thus changes how often an independent replay reaches the
table while preserving the score distribution among reports
of $h$.

\smallskip
\noindent\textbf{One required grant.}
With certain access, Coupled Replay and independent mixture
replay both reached 34.75\% power (Table~\ref{tab:cr-power}).
At $M=64$, their power fell to 32.31\% and 8.11\%,
respectively. At $M=256$, the expected number of grants
in 65 independent replays is only $65/256$. Power fell to
5.76\% for
independent replay but remained at 32.66\% for coupling.
Here $\epsilon=0.8$, so the final boundary $A$ can vary
across paths. The power invariance result in
Theorem~\ref{thm:cr-valid} assumes a common boundary.

At $M=64$, sharing the random tape raised power to 13.24\%.
The odds control adjusts the rank weights for the change
in grant probabilities. With the best of seven multipliers,
it reached 32.27\%. The paired gain from coupling was 0.037 percentage
points, with a 95\% Monte Carlo interval of
$[-0.196,0.271]$ (Table~\ref{tab:cr-contrasts}).

\smallskip
\noindent\textbf{Three ordered grants.}
Requiring three grants with probability $1/4$ each
preserves the joint access probability of $1/64$.
Coupling shares one threshold per stage. The odds control
multiplies the three likelihood corrections. At $\epsilon=0$, each
stage ends with the same boundary on every path. Thus every coupled replay
passes all three stages. Coupling gained 3.69 points over
the best multiplier. As $\epsilon$ increased to $0.4$ and
$0.8$, the gain narrowed to 1.74 and 0.72 points.
All three pointwise intervals excluded zero. We compare
methods within each design since the two designs differ
in the distribution of grant times.

\smallskip
\noindent\textbf{When coupling loses power.}
With grant timing nearly independent of $Z$, shared
seeds outperformed coupling by 2.545 points. In a second
control, we reduced access sixteenfold for $Z<1.9$.
Coupling then lost 4.188 points to odds adjustment.
A threshold that permits access mainly at high scores
can restrict the range of scores available for ranking.
Appendix~\ref{app:cr-failure} gives an example in which the
threshold fixes the signal across matches, leaving only
noise to determine the rank.

\subsection{Selective Power on Agent Reports}
\label{sec:cr-agent-results}

\noindent\textbf{What the agent selects.}
For each source, a median split defines a unit contrast
$v_\star$. We generate eight outcome tables with separate
credentials and independent signs $d_j\in\{-1,1\}$, with
$Y_j\sim\mathcal N(\delta d_jv_\star,I_n)$. The agent sees
the covariates and quartile means for each outcome. It uses
SQL and Python to choose a table $j$, a cohort and a
direction of comparison with the remaining rows.
Each replay fixes the other seven tables and the residual
of $Y_j$ orthogonal to the reported unit contrast $v$.
It regenerates the score along $v$ and updates the summaries
before the agent acts. Power is the rejection rate among
reports with $1.5d_jv^\top v_\star>0$. We also report
power on the subset with
$v=d_jv_\star$.

\smallskip
\noindent\textbf{Access and calibration.}
With independent mixture replay, 35.27--40.26\% of batches
on positive effects contained no new match
(Table~\ref{tab:cr-agents}). In such a batch the original
is the only row with positive weight, so the randomized
test rejects with probability $\alpha$. Coupled Replay
reduced the empty fraction to 0.83--1.28\%. Shared seeds
also kept this fraction below 3.2\%, yet their power was
8.47--11.02 points below coupling. A nonempty batch can still tell
us little about the rank of the original.

The stratified plug-in test rejected 10.42--11.05\% of
eligible null reports at the 5\% level. Using the upper
confidence limit brought this rate below 2\% on every
backbone, with power between 4.15\% and 9.27\%.
For Coupled Replay, empirical size ranged from 4.80\%
to 5.53\% and power from 24.99\% to 35.82\%.

\smallskip
\noindent\textbf{Comparing grant proposals.}
We used 15 development sources to fit the learned proposal
and 15 more to choose between learned and fixed odds.
In the backbone order of Table~\ref{tab:cr-agents}, this
selected learned, fixed and learned odds. Coupled Replay
gained 1.81, 1.79 and 1.94 points over these controls.
On Qwen3, learned odds attained higher test power than
the selected fixed multiplier, narrowing the gap to
0.61 points. Only DeepAnalyze's pooled 95\% interval
against the development-selected control excluded zero.
We computed these intervals by resampling held-out sources
jointly across methods, keeping all reports from each
source together.

\smallskip
\noindent\textbf{Variation across sources.}
The benchmark scores in Table~\ref{tab:cr-backbones}
measure answers to the original questions. The power
columns measure detection after the agent chooses a
comparison on the same sources with new outcomes.
On Qwen3, power reached 32.50\% on QRData and 22.01\%
on DAEval. The corresponding gaps for Qwen2.5 and
DeepAnalyze were each below three points. DABstep
contributed a single payments workspace with 7, 11 and
13 positive reports across the three backbones. We report
its results separately from the source resampling intervals.

\subsection{Where Does Coupling Help?}
\label{sec:cr-access-results}

\noindent\textbf{Access frequency.}
We group reports by the number of grants in a separate
batch of 65 independent mixture replays. This keeps the
outcomes of both competing tests out of the grouping rule.
The diagnostic calls are separate from the 65 executions
used to compute each test. With no diagnostic grants,
coupling gained 5.89, 5.66 and 11.35 points over the
selected odds controls (Table~\ref{tab:cr-strata}).
All three gains remained positive with 1--5 grants.
At 6--16 grants all intervals included zero.
With 17--65 grants, odds adjustment led by 3.29--4.88
points. The intervals excluded zero for Qwen2.5 and
DeepAnalyze but included zero for Qwen3. The pooled gain
therefore depends on how often the agent selects reports
in each access stratum. Restricting the analysis to reports
that recovered the exact signed contrast reduced the pooled
gains to 0.16, 1.02 and 0.46 points for Qwen2.5, Qwen3
and DeepAnalyze, respectively.

\smallskip
\noindent\textbf{Grant timing.}
When both runs obtained access, the first grant changed
steps in about 61\% of pairs in the lowest access stratum
and 32--33\% in the highest.
These shifts help explain why aligning runs by decision
index can miss a grant. The strata differ in both access
frequency and timing, so this comparison alone cannot
isolate the effect of timing.

\smallskip
\noindent\textbf{From grants to detections.}
Coupled Replay obtained access in 81.00--81.35\% of
replays, compared with 67.60--74.06\% for the selected
odds controls (Table~\ref{tab:cr-budget}). Only about a
quarter of coupled grants reproduced the report.
Counting all alternative attempts, including those that
produced no eligible report, coupling increased the
fraction of correctly directed rejections from 11.64\%
to 12.55\% on Qwen2.5, from 14.92\% to 15.97\% on Qwen3
and from 22.09\% to 23.36\% on DeepAnalyze.

\smallskip
\noindent\textbf{Matching computation time.}
We amortized fitting and tuning over 1,000 tests. On
development tasks, the time budget for 65 coupled replays
allowed 70--73 independent replays and
61--64 replays with the selected odds controls.
With these budgets fixed before testing,
coupling gained 2.04, 1.87 and 2.25 points of power over
the respective odds controls. Table~\ref{tab:cr-budget} reports the
realized times on held-out sources.
\section{Related Work}
\label{sec:cr-related}

\paragraph{Testing a selected comparison.}
In randomized experiments, \citet{wang2026agnostic} test a
prespecified hypothesis by rerunning the agent under new treatment
assignments. A common scoring rule lets them rank all reports even
when the agent pursues a different hypothesis on each run.
Our agent chooses a comparison and estimates its effect on
the same data \citep[for designs with separate data, see][]{yuan2026biowsp,chen2026falsefrontiers}.
Selective inference asks how unusual the observed effect is under
the null among runs that select the same comparison
\citep{fithian2014optimal}. In their study of coding agents,
\citet{gunsilius2026inference} identify the selected analysis by
its model and null hypothesis. We likewise allow different programs
to match if they agree on the cohort, outcome, contrast, direction
and test rule.

\paragraph{Learning from repeated selections.}
Black-box selective inference
pairs each simulated dataset with a binary indicator of whether
the agent selected the same \mbox{comparison}. Much~as likelihood-free
methods learn from simulations \citep{zhang2025dimension,zhang2026likelihood},
black-box methods estimate the selection probability by regressing
these indicators on data summaries \citep{markovic2019inference,liu2022blackbox}.
\citet{gunsilius2026inference} use the agent's code to allocate
replays. They run the original program on subsamples, stratify
them by the resulting $p$-values and estimate reselection rates
by replaying the agent independently within each stratum.
We adapt this stratification to the conditional Gaussian null
in Table~\ref{tab:cr-agents}. In our example, one agent rarely
opens the purchase table. Another always opens it but rarely
reports the target comparison. If their match probabilities agree
on every dataset, even adaptively chosen queries returning fresh
match indicators cannot distinguish the two agents
(Appendix~\ref{app:cr-bit}).

\paragraph{Sharing randomness across runs.}
\citet{he2026pseudo} sample from the selective distribution using
a pseudo-marginal Markov chain. Their basic sampler refreshes
the selection randomness at each proposal. The correlated variant
retains it in the state and proposes updates with a reversible
kernel. In Table~\ref{tab:cr-agents}, we combine each kernel with
the serial test of \citet{besag1989generalized}. Our continuation control branches
from a saved prefix \citep[cf.][]{ma2026hiddenapis}, while our shared-seed
control reuses each draw at the same decision index. Moving a grant
opportunity from step two to step three therefore changes which
draw governs access under shared seeds.

Common reaction paths align events across simulations by sharing
a clock for each reaction \citep{rathinam2010efficient}.
In counterfactual policy evaluation, \citet{oberst2019counterfactual}
draw latent noise conditional on observed transitions.
Coupled Replay uses the logged grant probabilities to draw one
threshold consistent with the observed first grant. Each replay
recomputes the cumulative access probability along its own
history. Until the first grant, the controller samples each
transition conditional on whether that probability has reached
the shared threshold. All other draws are fresh.
The odds controls in Table~\ref{tab:cr-agents} use the same local
probabilities to tilt grant odds and reweight each match by a
path likelihood ratio. With a shared threshold and exact conditional
sampling, the execution probabilities cancel from the likelihood
ratio, leaving only the data weight $r(D_i)$ on each match
(Theorem~\ref{thm:cr-valid}). Conditioning on the threshold can
reduce power when it carries information about the score
(Appendix~\ref{app:cr-failure}).
\section{Conclusion}
\label{sec:cr-conclusion}

Coupled Replay aligns runs by cumulative access probability,
so the original grant can guide a replay even when the
agent requests the table at a different step.
With exact grant probabilities, exact conditional sampling
and known data weights, the randomized rank is uniform
under the null given the report and the shared threshold.
In our counterexample, coupling produces more matches on
average than independent replay, yet power falls to the
nominal level because the threshold fixes the signal across
all matches (Appendix~\ref{app:cr-failure}).
We therefore recommend comparing selective power at a
fixed replay budget and reporting it by access frequency.
For all three backbones, estimated power favored coupling
in the two lowest access strata and the tuned odds control
in the highest (Table~\ref{tab:cr-strata}).
At a given access frequency, can the association between
the threshold and the score among matches predict which
method has higher power?

\clearpage
\begingroup
\small
\pdfbookmark[1]{References}{references}

\endgroup

\clearpage
\appendix
\section{Replaying an Open-Ended Analysis}
\label{app:cr-exec}

\subsection{Conditional Tool Execution}
\label{app:cr-protocol}

The controller records each decision distribution, the resulting transition,
and all state needed to reconstruct the policy. A deterministic function
$H(D,\ell)$ extracts a single report from a completed log. Failed runs,
including runs that exhaust the step budget without a valid submission,
receive a distinct failure label. The replay controller uses $h$ to identify
the required credential and to check the final report. The agent observes
neither the target report nor the threshold.

\paragraph{Sampling a branch.}
At a pending step, let $\Pi_t$ be the original law of the complete transition
$w$ given $D$ and the current history. It covers the action, generated
arguments, tool response, and state update. Let $\gamma_h(w)$ indicate a
grant of the required credential, suppressing the known history. Then
$a_t=\int\gamma_h(w)\,\Pi_t(dw)$. For $b\in\{0,1\}$ with
$p_{t,b}=\Pr_{\Pi_t}(\gamma_h=b)>0$, use
\begin{equation}
  \Pi_t(dw\mid b)=
  \frac{\mathbf 1\{\gamma_h(w)=b\}}{p_{t,b}}\,\Pi_t(dw).
  \label{eq:cr-branch}
\end{equation}
Here $p_{t,1}=a_t$ and $p_{t,0}=1-a_t$. If the tool choice determines
access, sum the probabilities of all granting entries in the deployed menu.
Restrict the menu to the chosen branch, renormalize, and sample the arguments
from the original conditional policy.

When tool success is random, excluding the tool from the no-access branch
changes the policy. For instance, suppose a request is made with probability
$0.4$ and succeeds with probability $0.5$, with no other access route.
Then $a_t=0.2$. Conditional on no access, the probability of a failed request
is $0.4(1-0.5)/(1-0.2)=0.25$. Its error message can change the next action.
Algorithm~\ref{alg:cr} commits that response exactly once.

\paragraph{Eligibility.}
Fix the replay rule for each report before deployment. Coupled replay requires
a prerequisite on every matching path and exact branch probabilities and
samplers on all reachable histories. A direct file read that bypasses the
credential invalidates that prerequisite. For reports lacking this interface,
use independent executions of the original policy with
\eqref{eq:cr-weight} and \eqref{eq:cr-p}. The same rank argument then applies
without $C$. Both procedures require a reproducible policy and environment.

\subsection{Regenerating the Data and Workspace}
\label{app:cr-gauss}

Consider fixed covariates and an outcome vector
$Y\sim\mathcal N(\mu,\sigma^2 I_n)$ in $\mathbb R^n$ with known $\sigma>0$.
For a candidate $h$, let $v\in\mathbb R^n$ be its signed contrast with
$\|v\|_2=1$. To test $v^\top\mu=0$, condition on the observed residual
$y_\perp=(I_n-vv^\top)Y_0$. Draw independent $Z_i\sim\mathcal N(0,1)$ and set
\begin{equation}
  Y_i=y_\perp+\sigma vZ_i,\qquad T(D_i)=v^\top Y_i/\sigma .
  \label{eq:cr-gauss}
\end{equation}
Before selection, the score is standard normal under this null and independent
of the residual by Gaussian orthogonality. Thus \eqref{eq:cr-gauss} implements
$G=P_0$. The contrast used to generate the data stays fixed even when a replay
chooses a different comparison. Such a replay receives zero weight.

For example, suppose the agent can inspect the mean spending of a
customer segment before requesting individual records. Let
$u\in\mathbb R^n$ be the vector of averaging weights. The public summary on
dataset $i$ is $u^\top y_\perp+\sigma(u^\top v)Z_i$. When $u^\top v\ne0$,
a change in the score changes the summary and can move the request
to a different step. The executor still requires the credential to
verify the reported comparison against individual records.

Reset files and caches. Rebuild all tables and summaries that
depend on $Y_i$. If a policy retrieves past observations,
restore its initial memory and update it only with observations
from this replay. Given the original task, the agent may revise
its SQL, Python code and cohort on $D_i$. Only the report fields
determine a match.

When the prefix through the grant decision has the same law for every
regenerated dataset, a simpler control shares that prefix. Condition on
the observed prefix, regenerate the granted records, and sample the
suffix independently on each dataset. The common prefix law cancels in
the rank proof. If a summary changes with $Z_i$, the prefix can itself
carry information about the score, invalidating this cancellation.

\paragraph{Cost.}
Algorithm~\ref{alg:cr} reads the observed prefix once and generates $B$ new
runs using at most $Bt_{\max}$ decisions. Beyond the agent state, the boundary
and the three sums in \eqref{eq:cr-p} take constant space. A comparison at
equal run counts allows different costs for evaluating $a_t$, sampling
branches, generating tokens, executing tools, and retrying failed calls.

\section{Proofs and Extensions}
\label{app:cr-proofs}

\subsection{Recovering the Threshold from a Log}
\label{app:cr-law}

\begin{crprop}[Recovery]\label{prop:cr-recover}
Fix the prerequisite for $h$ even on nonmatching runs. An initial
uniform $C$ on $(0,1]$ preserves the original log law given $D$.
Its conditional law given $D_0,\ell_0$ is \eqref{eq:cr-posterior}.
\end{crprop}

\paragraph{Proof of Proposition~\ref{prop:cr-recover}.}
Fix $D$ and one candidate $h$ before introducing $C$. Write $K_D$ for
the original law of $\ell$ and $K_{D,c}$ for its law with $C=c$.
Integrate out the random numbers used to sample transitions. For a log
with first access at $\tau$, set $I(\ell)=(F_{\tau-1},F_\tau]$.
For a log ending after $m$ steps without access, set $I(\ell)=(F_m,1]$.
By the chain rule,
\begin{equation}
  \frac{dK_{D,c}}{dK_D}(\ell)=
  \frac{\mathbf 1\{c\in I(\ell)\}}{|I(\ell)|}.
  \label{eq:cr-log}
\end{equation}
For a grant, the original branch probabilities have product
$a_\tau\prod_{j<\tau}(1-a_j)=F_\tau-F_{\tau-1}$. Without a grant,
the product is $\prod_{j\le m}(1-a_j)=1-F_m$. The threshold replaces that
product by the interval indicator. All conditional transitions in
\eqref{eq:cr-branch} and all subsequent policy draws cancel.
Zero-length intervals have zero probability under $K_D$.

Integrating \eqref{eq:cr-log} over $c\in(0,1]$ recovers $K_D$. Conversely,
given $D,\ell$, the density of $C$ is constant on $I(\ell)$ and zero
elsewhere. Conditioning further on $H(D,\ell)$ changes nothing. Applying
this calculation to $\ell_0$ gives \eqref{eq:cr-posterior} without recovery
of the original random seed.

\subsection{Access Probabilities and Ordered Grants}
\label{app:cr-overlap}

Generate a potential history independently of $C$ by following
the no-access branch until termination. If $a_t=1$, stop at
$F_t=1$. Denote the final boundary by $A$. A replay uses the
prefix of this history until the first crossing.

\begin{crprop}[Joint access]\label{prop:cr-overlap}
For two fixed potential histories with boundaries $A_1,A_2$, a shared
uniform threshold attains the largest joint access probability allowed
by the marginals, $\min\{A_1,A_2\}$. Given $D_0,\ell_0$ and a fresh potential history,
the replay access probability is
\begin{equation}
  \frac{[\min\{A,c_+\}-c_-]_+}{c_+-c_-},
  \qquad [y]_+=\max\{y,0\}.
  \label{eq:cr-overlap}
\end{equation}
\end{crprop}

\paragraph{Proof of Proposition~\ref{prop:cr-overlap}.}
Using the same conditional no-access draws in the potential history
and the replay gives identical updates until the first crossing.
Thus the replay gains access exactly when $C\in(0,A]$.
For two fixed histories, no coupling with these marginal probabilities
can place more than $\min\{A_1,A_2\}$ mass on joint access. The common
threshold attains this bound by nesting the two intervals. After observing
$\ell_0$, intersect $(0,A]$ with $(c_-,c_+]$ and divide the intersection
length by $c_+-c_-$. This yields \eqref{eq:cr-overlap}. The online procedure
never generates the unused part of a potential history.

\paragraph{Several required grants.}
Suppose every match requires $k$ distinct grants at strictly increasing
steps in a fixed order. In the forward process, assign an independent
uniform threshold to each stage. Reset $F$ after a grant and carry the full
history into the next stage. For a matching log the likelihood ratios in
\eqref{eq:cr-log} multiply, one per stage. The conditional threshold law is
therefore uniform on the product of the $k$ observed intervals. Draw each
coordinate independently once, share the vector across replays, and condition
on the vector in the validity argument of Theorem~\ref{thm:cr-valid}. For reports
that admit matching paths without this strict order, designate
a single prerequisite for $h$ before deployment.

\subsection{The Conditional Rank of the Original Run}
\label{app:cr-rank}

Let $s_{h,c}(D)$ be the probability of reporting $h$ on $D$
with threshold $c$, and set $z_c=\mathbb E_0[s_{h,c}(D)]$.
The conditional validity claim is that for almost every
threshold under the selected null,
\begin{equation}
  \Pr\nolimits_0(p_R\le u\mid H_0=h,C)=u,\quad 0\le u\le1 .
  \label{eq:cr-valid}
\end{equation}

\paragraph{Proof of Theorem~\ref{thm:cr-valid}.}
Fix $c$ with $z_c>0$. A replay row has law
$Q_c(dD,d\ell)=G(dD)K_{D,c}(d\ell)$. By Proposition~\ref{prop:cr-recover},
the original row given $H_0=h,C=c$ has null law
\begin{equation}
  \begin{aligned}
    &\frac{\mathbf 1\{H(D,\ell)=h\}P_0(dD)K_{D,c}(d\ell)}{z_c}\\
    &\qquad=\frac{r(D)\,\mathbf 1\{H(D,\ell)=h\}}{z_c}\,Q_c(dD,d\ell).
  \end{aligned}
  \label{eq:cr-row}
\end{equation}
Both rows use $K_{D,c}$. An extra factor $1/|I(\ell)|$ would count the
threshold information twice.

Permute all rows uniformly. Write $\mathcal P$ for the resulting panel
without origin labels, $J$ for the hidden position of the original, and
$\widetilde W_i$ for the weight at position $i$. Given $J=i$, the joint
density relative to $Q_c^{\otimes(B+1)}$ is $\widetilde W_i/z_c$.
Bayes' rule gives
\begin{equation}
  \Pr\nolimits_0(J=i\mid\mathcal P,H_0=h,C=c)
  =\frac{\widetilde W_i}{\sum_j\widetilde W_j}.
  \label{eq:cr-index}
\end{equation}
Order distinct positive-weight scores from largest to smallest. Each
block is selected with probability equal to its normalized weight. Given
the block, \eqref{eq:cr-p} is uniform on the interval of that length
following all higher blocks. The intervals partition $[0,1]$ up to
endpoints. This proves \eqref{eq:cr-valid} even for discrete scores.
The result averages over the observed log conditional on $h,c$.
Integrating over the threshold yields
$\Pr_0(p_R\le\alpha\mid H_0=h)=\alpha$.

\emph{Power under rare access.}
Suppose $A=1/M$ on every potential history, as defined in
Appendix~\ref{app:cr-overlap}, and that the probability of
reporting $h$ given a grant is $q(D)$ at every eligible history.
A grant is necessary for $h$. By Proposition~\ref{prop:cr-overlap},
$s_{h,c}(D)=q(D)\mathbf 1\{c\le 1/M\}$.
For each fixed data law $P_j$ with $\mathbb E_j q>0$, the joint
law of the original data and threshold after selection is
\begin{equation}\label{eq:cr-access-factor}
 \begin{aligned}
 &\Pr_j(D_0\in dD,C\in dc\mid H_0=h)\\
 &\quad=\frac{s_{h,c}(D)P_j(dD)\,dc}{\mathbb E_j q/M}\\
 &\quad=\frac{q(D)P_j(dD)}{\mathbb E_j q}\,
             M\mathbf 1\{0<c\le 1/M\}\,dc .
 \end{aligned}
\end{equation}
The first factor is independent of $M$. For each threshold
in the support of the second factor, every replay draws data
from $G$ and reports $h$ with conditional probability $q(D)$.
The joint law of the scores and weights in \eqref{eq:cr-p}
is therefore the same for every $M$ at fixed $B,G,T,q$
and data laws. The independent randomization preserves this
identity in law, proving the power claim.

\paragraph{Integrating the randomization.}
Let $W$ be the total weight, $W_>$ the mass above $T_0$, and $W_{\rm tie}$
the mass tied with $T_0$. Write $[y]_0^1=\min\{1,\max\{0,y\}\}$. Given the
labeled rows, the rejection probability is $[(\alpha W-W_>)/W_{\rm tie}]_0^1$.
The simulations average this quantity. The conservative test sets $R=1$,
which takes the upper endpoint of each rank interval.

\subsection{Equality of the Two Reference Tails}
\label{app:cr-tail}

For $z_c>0$, the null tail used at that threshold is
\begin{equation}
  p_c(x)=\frac{\mathbb E_0[s_{h,c}(D)\,\mathbf 1\{T(D)\ge x\}]}{z_c}.
  \label{eq:cr-extra}
\end{equation}
With $G$ fixed and a continuous null score given $H=h,C=c$, $p_R$
converges almost surely to $p_c(T_0)$ as $B$ grows. By
Proposition~\ref{prop:cr-recover}, the density of $C$ given $H=h$
under the null is $z_c/z$. Hence
\begin{equation}
  p_\infty(x)=\int_{\{c:z_c>0\}}p_c(x)\,\frac{z_c}{z}\,dc .
  \label{eq:cr-mixture}
\end{equation}

\begin{crprop}[Equal tails]\label{prop:cr-tail}
The equality $p_c(x)=p_\infty(x)$ holds for every $x$ at
almost every selected $c$ if and only if $T(D)$ and $C$
are independent given $H=h$ under the null.
\end{crprop}

\paragraph{Proof of Proposition~\ref{prop:cr-tail}.}
Under the forward construction, $C$ is initially uniform independently of
$D$. The joint null mass of $H=h$ and $C\in dc$ is $z_c\,dc$, so
$z=\int_0^1 z_c\,dc$. Disintegrating the selected law gives
\eqref{eq:cr-mixture}. Equality of the conditional and marginal tails at
all rational cutoffs determines equality of the score laws on a common
set of thresholds of full selected probability. This is conditional
independence, which in turn gives equality at every real cutoff.

Fix $G,c$ with $z_c>0$. Write $T'$ for a fresh null score drawn
conditionally on $H=h,C=c$. The expected replay weight is $z_c$ and
the expected weight above $x$ is $z_c\Pr(T'>x)$. Hold the original row
and $R$ fixed. Applying the strong law to the total, higher, and tied
weights along one sequence of replays gives
\begin{equation}
  p_R \ \longrightarrow\ \Pr(T'>T_0)+R\Pr(T'=T_0)
  \label{eq:cr-limit}
\end{equation}
almost surely. For an atomless score this equals $p_c(T_0)$.

\paragraph{The role of grant timing.}
When $A=1/M$ on every potential history and the reporting
probability given a grant depends only on $D$,
\eqref{eq:cr-access-factor} gives equal tails. With
time-dependent reporting, $C$ can reveal the entire signal
even at constant $A$. In Appendix~\ref{app:cr-failure}, coupling
raises the match rate from $1/64$ to $1/2$ but reduces power
from $6.60\%$ to $5\%$ at $B=65$ and $\alpha=0.05$.

\paragraph{Random access rates.}
Suppose $s_{h,c}(D)=g(c)q(D)$ for nonnegative functions $g,q$.
The factor $g(c)$ cancels in \eqref{eq:cr-extra}. For example, let $A$
take values $1/(2M)$ and $3/(2M)$ with equal probability independently
of $D$, for $M\ge2$. If the reporting probability is $q(D)$ after every
grant, then $g(c)=\Pr(A\ge c)$. The tails coincide even though for
$c>1/(2M)$ in the selected range only half the replays obtain access.
Equality of null tails alone gives no finite-budget power ordering.

\subsection{Scaling the Threshold}
\label{app:cr-scale}

To isolate the effect of data-dependent access rates, fix a positive finite
function $f(D)$ before observing the data. Share $S=C/f(D_0)$ and set
$c_i=S f(D_i)$. For $c_i>1$, assign the failure label without simulating a
log. Otherwise, run the threshold procedure at $c_i$. The observed row
retains $c_0=C$. Since $dc_i=f(D_i)\,dS$, the selected original has a
density relative to the replay law at fixed $S$ proportional to
\begin{equation}
  W_i^{(f)}=r(D_i)f(D_i)\,\mathbf 1\{c_i\le1,\ H_i=h\}.
  \label{eq:cr-scale}
\end{equation}
Substitution in \eqref{eq:cr-index} proves validity given $h,S$. For
example, if $A=f(D)/M\le1$ on every potential history, selection implies
$S\le1/M$ and every replay accesses. The main procedure fixes $f=1$.

\section{Power of the Randomized Rank}
\label{app:cr-rank-power}

\subsection{Rejection Mass in an Upper Tail}
\label{app:cr-panel}

Fix the policy, proposal $G$, budget $B\ge1$, and level
$0<\alpha<1$. For $j\in\{0,1\}$ assume $\mathbb E_j s_h>0$
and write $P_j^h(dD)=s_h(D)P_j(dD)/\mathbb E_j s_h$.
Throughout this section $P_1\ll P_0$ and
$dP_1^h/dP_0^h=L(T)$ for a nondecreasing $L$.
Let $\nu$ denote the law of $T$ under $P_0^h$.
Both methods use the same $B,G$ and rank \eqref{eq:cr-p}.
Independent replay draws a fresh threshold for each run.
Write $\Delta=\beta_{\rm cpl}-\beta_{\rm ind}$ for the difference
in rejection probabilities under $P_1$ given $H_0=h$.

A reference panel consists of $n=B+1$ proposal rows. Using
the log kernels of Appendix~\ref{app:cr-law}, let
$Q_c(dD,d\ell)=G(dD)K_{D,c}(d\ell)$ and
$\overline Q=\int_0^1 Q_c\,dc$. We use the two panel laws
\begin{equation}\label{eq:cr-reference-panels}
 \mathcal P_{\rm cpl}=\int_0^1 Q_c^{\otimes n}\,dc,
 \qquad \mathcal P_{\rm ind}=\overline Q^{\otimes n}.
\end{equation}
Index the rows by $1,\ldots,n$. For an upper set $E$ of
scores, membership of $y$ in $E$ implies membership of
every larger score. Set
\begin{equation}\label{eq:cr-mass}
 \begin{aligned}
 S&=\sum_i W_i,\qquad S_E=\sum_{i:T_i\in E} W_i,\\
 M_E(W)&=\min\{\alpha S,S_E\},\\
 K_G(E)&=\frac{\mathbb E_{\rm cpl}M_E(W)
              -\mathbb E_{\rm ind}M_E(W)}{nz},
 \end{aligned}
\end{equation}
where the two expectations use \eqref{eq:cr-reference-panels}.
Take a nonnegative monotone version of $L$ and read all
products with zero weight as zero. Panels with $S=0$ contribute zero. In the actual test the
selected original has positive weight.

The rank assigns rejection mass to the largest scores first.
Thus $M_E(W)$ is the total mass assigned to $E$ and $K_G(E)$
measures its change under coupling.

\begin{crthm}[Power at a fixed budget]\label{thm:cr-power}
For a fixed $G$, coupling has $\Delta\ge0$ simultaneously
for all alternatives in the stated class if and only if
$K_G(E)\ge0$ for every upper set $E$.

For $G=P_0$ and equal tails (Proposition~\ref{prop:cr-tail}),
let $\Gamma$ be the increase in the probability of at least
one matching replay under the selected null. If $\Gamma\ge0$,
then $\Delta\ge m_\alpha D_L\Gamma$, where
$m_\alpha=\min\{\alpha,1-\alpha\}$ and
$D_L=\mathbb E|L(Y)-L(Y')|/2$ for independent selected null
scores $Y,Y'$. For atomless selected null scores, $\Gamma\ge0$
is also necessary for uniform dominance, and the coefficient
$m_\alpha\Gamma$ is sharp whenever $\Gamma\ge0$.
\end{crthm}

\begin{proof}[Proof of Theorem~\ref{thm:cr-power}, general proposals]
\emph{Changing the law of one row.}
Hide the original at a uniformly random index $J$.
Under the selected null the threshold density is $z_c/z$.
Combining it with \eqref{eq:cr-row} and tilting by $L(T_i)$
gives the joint alternative law for $J=i$, the threshold
and the ordered panel $\mathbf x$,
\begin{equation}\label{eq:cr-panel-tilt}
 \begin{aligned}
 &\Pr_1(J=i,C\in dc,\mathbf X\in d\mathbf x\mid H_0=h)\\
 &\quad=\frac{1}{n}\frac{z_c}{z}
          \frac{L(T_i)W_i}{z_c}\,dc\,Q_c^{\otimes n}(d\mathbf x)\\
 &\quad=\frac{L(T_i)W_i}{nz}\,dc\,Q_c^{\otimes n}(d\mathbf x).
 \end{aligned}
\end{equation}
The middle line holds for $z_c>0$. For $z_c=0$,
$\mathbb E_{Q_c} W_i=0$, so the last line still applies.
Integrating over $c$ leaves the density $L(T_i)W_i/(nz)$
relative to $\mathcal P_{\rm cpl}$. With fresh randomness,
the selected original has density $L(T_i)W_i/z$ relative to
$\overline Q$, giving the same expression for $J=i$ relative
to $\mathcal P_{\rm ind}$. In both cases the factor $1/n$
comes from hiding the original.

\emph{Allocating rejection mass.}
Let $a_i$ be $W_i$ times the rejection probability in
\eqref{eq:cr-p} with row $i$ as the original, setting
$a_i=0$ for $W_i=0$. A tied block of weight $v$ with total
weight $b$ above it receives $[\alpha S-b]_+$ capped at $v$.
The randomization splits this mass in proportion to the
row weights. Thus $\sum_i a_i=\alpha S$.
For $t\ge0$, put $E_t=\{y:L(y)>t\}$. This upper set
consists of whole score blocks, giving
\begin{equation}\label{eq:cr-panel-layers}
 \begin{aligned}
 \sum_i L(T_i)a_i
 &=\int_0^\infty\sum_{i:T_i\in E_t}a_i\,dt\\
 &=\int_0^\infty M_{E_t}(W)\,dt
 \le\sum_i L(T_i)W_i.
 \end{aligned}
\end{equation}
Each proposal row has $\mathbb E[L(T_i)W_i]=z$ after
averaging its threshold. Tonelli's theorem and
\eqref{eq:cr-panel-tilt} therefore give finite integrals
for both methods $j\in\{\mathrm{cpl},\mathrm{ind}\}$,
\begin{equation}\label{eq:cr-panel-power}
 \begin{aligned}
 \beta_j
 &=\frac{1}{nz}\mathbb E_j\sum_i L(T_i)a_i
   =\frac{1}{nz}\int_0^\infty\mathbb E_j M_{E_t}(W)\,dt,\\
 \Delta&=\int_0^\infty K_G(E_t)\,dt .
 \end{aligned}
\end{equation}
Both panel laws have the same one-row marginals. Hence
$\mathbb E_j S=nz$ and $\mathbb E_j S_E=nz\,\nu(E)$.
Writing $X_E=S_E-\alpha S$ and expanding the minimum in
\eqref{eq:cr-mass} yields a second expression,
\begin{equation}\label{eq:cr-panel-absolute}
 K_G(E)=\frac{\mathbb E_{\rm ind}|X_E|
                   -\mathbb E_{\rm cpl}|X_E|}{2nz}.
\end{equation}
Thus the comparison measures how closely the upper tail
fills the available rejection mass.

\emph{Necessity and sharpness.}
If $K_G(E)\ge0$ for every upper set, then
\eqref{eq:cr-panel-power} gives $\Delta\ge0$.
For $\nu(E)=0$ the upper weight vanishes almost surely,
and for $\nu(E)=1$ it equals $S$. Both give $K_G(E)=0$.
For $u=\nu(E)\in(0,1)$, we have $P_0(T\in E)\ge zu>0$.
Choose $P_1=P_0(\cdot\mid T\in E)$. After selection,
\begin{equation}\label{eq:cr-lift}
 \begin{aligned}
 P_1^h(dD)
 &=\frac{s_h(D)\mathbf 1\{T(D)\in E\}\,P_0(dD)}
         {\mathbb E_0[s_h(D)\mathbf 1\{T(D)\in E\}]}\\
 &=\frac{\mathbf 1\{T(D)\in E\}}{u}\,P_0^h(dD).
 \end{aligned}
\end{equation}
Now $E_t=E$ for $0\le t<1/u$ and is empty thereafter.
Consequently $\Delta=K_G(E)/u$, proving necessity.

For independent $Y,Y'\sim\nu$, set $u(t)=\nu(E_t)$.
Integrating the absolute difference between the level
indicators of $L(Y)$ and $L(Y')$ gives
\begin{equation}\label{eq:cr-gini}
 D_L=\tfrac12\mathbb E|L(Y)-L(Y')|
     =\int_0^\infty u(t)(1-u(t))\,dt .
\end{equation}
When nontrivial upper sets exist, dividing
\eqref{eq:cr-panel-power} by \eqref{eq:cr-gini}
gives a weighted average of the ratios on the right below.
Each ratio is attained by \eqref{eq:cr-lift}, for which
$D_L=1-u$. Hence the exact lower envelope is
\begin{equation}\label{eq:cr-weighted-envelope}
 \inf_{L:\,D_L>0}\frac{\Delta}{D_L}
 =\inf_{E:\,0<\nu(E)<1}\frac{K_G(E)}{\nu(E)(1-\nu(E))}.
\end{equation}
The infima range over the stated monotone alternatives
and score upper sets, respectively.
\end{proof}

\paragraph{Which likelihood ratio matters?}
The change of measure only needs the selected joint law
of $(T,r,C)$ to have density $L(T)$ relative to its null
law. Indeed, conditional on these variables for the original,
the other rows use the same kernels under both hypotheses.
The rank uses the original through $(T,r)$ alone. Tilting
this reduced experiment therefore gives the same power
identity \eqref{eq:cr-panel-power}.

A monotone ratio for the score alone can give the opposite
prediction. Take $G=P_0$, $B=1$ and let $T$ be uniform on
$(0,1)$ independently of a bit $V$ with $\Pr_0(V=1)=3/4$.
Grant with probability $1/2$ at the first step and with
certainty at the second if still pending. Report $h$ on a
first-step grant with $V=1$ and a second-step grant with
$V=0$. Then $s_h=1/2$, the score tails coincide, and $z_c$
is $3/4$ and $1/4$ on the two halves. Selection weights
these halves by $3/4$ and $1/4$, so $\Gamma=1/8$.

Take $P_1=P_0(\cdot\mid T>1/2,V=0)$. The selected score
ratio is $2\mathbf 1\{T>1/2\}$, yet every selected threshold
lies in the second half. Given a match, the original beats
the replay with probability $3/4$. Randomization in the
two ranks gives power
$\tfrac34\min\{2\alpha,1\}+\tfrac14[2\alpha-1]_+
=\alpha+m_\alpha/2$. Thus the gap is
$(1/4-1/2)m_\alpha/2=-m_\alpha/8$.

\subsection{From Proposal Rows to Matched Scores}
\label{app:cr-layers}

Take $G=P_0$. Let $\nu_c$ be the null law of $T$ given
$h,c$ for $z_c>0$. Write $\mu(dc)=z_c\,dc/z$ for the
selected null law of $C$. For the upper sets in
\eqref{eq:cr-panel-layers}, put
\begin{equation}\label{eq:cr-level-set}
 u_c(t)=\nu_c(E_t),\qquad u(t)=\int u_c(t)\,\mu(dc).
\end{equation}
Set $u_c(t)=0$ when $z_c=0$. Integrating $u(t)$
over $t\ge0$ gives $\mathbb E_{P_0^h}L(T)=1$.

Let $\pi_{n,j}(x)=\binom nj x^j(1-x)^{n-j}$ for $0\le j\le n$,
with endpoint values by continuity. Define
\begin{align}
 V_n(u)&=\sum_{j=0}^n\pi_{n,j}(u)\min\{j/n,\alpha\},
 \label{eq:cr-vn}\\
 \Psi(x,u)&=\sum_{k=0}^B\pi_{B,k}(x)V_{k+1}(u).
 \label{eq:cr-psi}
\end{align}
For $n$ matches, $V_n(u)$ is the expected rejection mass in
the upper set per matched row. In $\Psi(x,u)$ the original
always matches. Each of the $B$ replays matches independently
with probability $x$, giving $k+1$ rows in the rank when $k$
replays match.

\begin{crlemma}[Power at score cutoffs]\label{lem:cr-layers}
For the randomized test \eqref{eq:cr-p}, including tied scores,
the two selective powers satisfy
\begin{align}
 \beta_{\rm cpl}
 &=\int_0^\infty\!\!\int \Psi(z_c,u_c(t))\,\mu(dc)\,dt,
 \label{eq:cr-power-c}\\
 \beta_{\rm ind}
 &=\int_0^\infty \Psi(z,u(t))\,dt .
 \label{eq:cr-power-i}
\end{align}
\end{crlemma}

\begin{proof}[Proof of Lemma~\ref{lem:cr-layers}]
In a reference panel of $N=B+1$ rows with threshold $c$,
each row independently matches with probability $z_c$.
Given the matching indices, the $m$ matched scores are
independent with law $\nu_c$. The count in $E_t$ thus has
law $\operatorname{Binomial}(m,u_c(t))$, so the expected
mass is $mV_m(u_c(t))$ for $m\ge1$. Using
$m\pi_{N,m}(x)=Nx\pi_{B,m-1}(x)$ gives
\begin{equation}\label{eq:cr-count-bias}
 \begin{aligned}
 \mathbb E_{Q_c^{\otimes N}}M_{E_t}(W)
 &=\sum_{m=1}^{N}m\pi_{N,m}(z_c)V_m(u_c(t))\\
 &=Nz_c\sum_{k=0}^B\pi_{B,k}(z_c)V_{k+1}(u_c(t))\\
 &=Nz_c\Psi(z_c,u_c(t)).
 \end{aligned}
\end{equation}
Integrating over uniform $c$ and dividing by $Nz$ in
\eqref{eq:cr-panel-power} gives \eqref{eq:cr-power-c}.
With fresh thresholds, each proposal row has marginal
match probability $z$ and conditional score law $\nu$.
The same count identity with $z,u(t)$ yields
\eqref{eq:cr-power-i}.
\end{proof}

\begin{crcor}[Matches across a cutoff]\label{cor:cr-unequal}
For an upper set $E$ let $a_c=z_c\nu_c(E)$ (zero if $z_c=0$),
$b_c=z_c-a_c$,
and use bars for integrals over uniform $c$. If
$\alpha(B+1)\le1$, then
\begin{equation}\label{eq:cr-cut}
 K_{P_0}(E)=\frac{\alpha}{z}\left[
 \bar b(1-\bar a)^B-\int_0^1 b_c(1-a_c)^B\,dc\right].
\end{equation}
For $B=1$ this gives $\alpha\operatorname{Cov}(a_C,b_C)/z$
with $C$ uniform.
\end{crcor}

\begin{proof}[Proof of Corollary~\ref{cor:cr-unequal}]
One upper match absorbs the full rejection mass since
$\alpha S\le1$. The mass lost when none occurs is
$\alpha$ times the count of lower matches. At fixed $c$
each of the $B+1$ rows contributes to this count with
probability $b_c(1-a_c)^B$. With fresh thresholds that
probability is $\bar b(1-\bar a)^B$. The expected total
mass before this loss is $\alpha(B+1)z$ in both panels.
Subtracting the two losses proves \eqref{eq:cr-cut}.
Expanding the products gives the covariance at $B=1$.
\end{proof}

\subsection{The Exact Value of One More Match}
\label{app:cr-delete}

\citet{hope1968simplified} studied power as the Monte Carlo
reference set grows at reciprocal significance levels.
Randomizing within ties gives the exact increment at any
level. It depends on a single count at the rejection boundary.

\begin{crlemma}[One additional row]\label{lem:cr-increment}
Fix $n\ge1$. Put $N=n+1$, $j=\lceil n\alpha\rceil$,
$\theta=n\alpha-\lfloor n\alpha\rfloor$, and
$\lambda_n=\min\{j\theta,(N-j)(1-\theta)\}/(nN)$.
For every $u\in[0,1]$,
\begin{equation}\label{eq:cr-increment}
 V_{n+1}(u)-V_n(u)=\lambda_n\pi_{N,j}(u)\ge0.
\end{equation}
For $0<u<1$, equality holds exactly when $n\alpha$ is an integer.
\end{crlemma}

\begin{proof}[Proof of Lemma~\ref{lem:cr-increment}]
Draw $N$ independent Bernoulli variables of mean $u$. Delete one
uniformly chosen variable, leaving $n$ independent variables. Given
$m$ successes before deletion, the remaining count equals $m-1$
with probability $m/N$ and $m$ with probability $(N-m)/N$. Set
$b=n\alpha$. Multiplying the conditional gain by $N$ gives
\begin{equation}\label{eq:cr-delete}
 \begin{aligned}
 D_m={}&\min\{m,N\alpha\}\\
 &-\frac{(N-m)\min\{m,b\}+m\min\{m-1,b\}}{n}.
 \end{aligned}
\end{equation}
For $m\le b$, the numerator in the fraction is
$(N-m)m+m(m-1)=nm$, so $D_m=0$. For $m\ge b+1$, it equals
$Nb$, and $m\ge b+1>N\alpha$ gives $D_m=0$ again.
The open interval $(b,b+1)$ contains no integer if $\theta=0$.
Otherwise its only integer is $j$, with $b=j-1+\theta$.
Subtracting the deletion term from both candidates gives
\begin{equation}\label{eq:cr-boundary-mass}
 \begin{aligned}
 nD_j
 &=\min\{nj,Nb\}-(N-j)b-j(j-1)\\
 &=\min\{(N-j)(j-b),j(b-j+1)\}\\
 &=\min\{(N-j)(1-\theta),j\theta\}>0 .
 \end{aligned}
\end{equation}
Averaging $D_m/N$ with weights $\pi_{N,m}(u)$ proves
\eqref{eq:cr-increment}, including the integer case.
\end{proof}

Suppose now that the tails coincide as in
Proposition~\ref{prop:cr-tail}. The selected score law is $\nu$ at
almost every selected threshold. Tilting by $L(T_0)$ gives
the selected alternative law $L(y)\nu(dy)\mu(dc)$ for $(T_0,C)$.
Define $\beta_k$ as the power with exactly $k$ independent matched
null scores from $\nu$ and one original score from $L\,d\nu$.
This definition applies even to counts of probability zero. Set
$\delta_k=\beta_{k+1}-\beta_k$. Lemmas~\ref{lem:cr-layers}
and~\ref{lem:cr-increment} give, with $n=k+1$,
\begin{equation}\label{eq:cr-panel-increment}
 \begin{aligned}
 \beta_k&=\int_0^\infty V_{k+1}(u(t))\,dt,\\
 \delta_k&=\lambda_n\int_0^\infty
                 \pi_{n+1,\lceil n\alpha\rceil}(u(t))\,dt\ge0 .
 \end{aligned}
\end{equation}
Taking $n=1$ in \eqref{eq:cr-panel-increment} and using
\eqref{eq:cr-gini} gives $\beta_0=\alpha$ and $\delta_0=m_\alpha D_L$,
where $m_\alpha=\min\{\alpha,1-\alpha\}$. A nonconstant $L$ makes the first match strictly useful.
At level $\alpha=0.05$, however, increasing the number of
matching replays from $19$ to $20$ leaves power unchanged.
The panel before this addition has $n=20$ rows including the
original, so $n\alpha=1$ and $\lambda_n=0$.

\subsection{Ordering the Match Counts}
\label{app:cr-counts}

Let $K$ be the number of matching replays. For $0\le k<B$ write
\begin{align}
 S_k(x)&=\sum_{i=k+1}^B\pi_{B,i}(x),
 \label{eq:cr-sk}\\
 \Gamma_k&=\int S_k(z_c)\,\mu(dc)-S_k(z).
 \label{eq:cr-gammak}
\end{align}
Thus $\Gamma_k$ is the difference in the two probabilities of
$K>k$ under the selected null. In particular,
\begin{equation}\label{eq:cr-first-hit}
 \Gamma=\Gamma_0=(1-z)^B-\int (1-z_c)^B\,\mu(dc).
\end{equation}
The stochastic order follows from the binomial mixture
criterion of \citet[Example~2]{yu2009stochastic}. We derive a
bound for each count tail that also covers endpoint probabilities.

\begin{crlemma}[Ordering by the first tail]\label{lem:cr-tails}
If $\Gamma_0\ge0$, then $\Gamma_k\ge0$ for every $0\le k<B$.
More precisely, with $x_\star=S_0^{-1}(S_0(z)+\Gamma_0)$,
\begin{equation}\label{eq:cr-tail-lower}
 \Gamma_k\ge S_k(x_\star)-S_k(z).
\end{equation}
The bound \eqref{eq:cr-tail-lower} holds for either sign of $\Gamma_0$.
\end{crlemma}

\begin{proof}[Proof of Lemma~\ref{lem:cr-tails}]
Since $S_0(x)=1-(1-x)^B$ increases continuously from zero to
one, its inverse is defined on $[0,1]$. Differentiation cancels
adjacent binomial terms. Taking $\pi_{n,j}=0$ outside $0\le j\le n$,
for $0<x<1$ we have
\begin{equation}\label{eq:cr-deriv}
 \begin{aligned}
 S_k'(x)
 &=B\sum_{i=k+1}^B(\pi_{B-1,i-1}(x)-\pi_{B-1,i}(x))\\
 &=B\pi_{B-1,k}(x),\\
 \frac{S_k'(x)}{S_0'(x)}
 &=\binom{B-1}{k}\left(\frac{x}{1-x}\right)^k .
 \end{aligned}
\end{equation}
The ratio is nonnegative and nondecreasing. Hence
$f_k=S_k\circ S_0^{-1}$ is increasing and convex on the open
interval, and continuity extends convexity to both endpoints.
Applying Jensen's inequality before using the sign assumption gives
\begin{equation}\label{eq:cr-jensen-count}
 \begin{aligned}
 \int S_k(z_c)\,\mu(dc)
 &=\int f_k(S_0(z_c))\,\mu(dc)\\
 &\ge f_k\left(\int S_0(z_c)\,\mu(dc)\right)\\
 &=f_k(S_0(z)+\Gamma_0)=S_k(x_\star).
 \end{aligned}
\end{equation}
If $\Gamma_0\ge0$, the last term is at least
$f_k(S_0(z))=S_k(z)$. This proves both assertions.
\end{proof}

\subsection{Proof and Sharpness of the Power Bound}
\label{app:cr-power-proof}

\begin{proof}[Proof of Theorem~\ref{thm:cr-power}, equal tails]
Let $b(x)$ denote power with independent matches of probability
$x\in[0,1]$, so $b(x)=\sum_{i=0}^B\pi_{B,i}(x)\beta_i$.
Since $\beta_i=\alpha+\sum_{k<i}\delta_k$, interchanging two finite
sums gives
\begin{equation}\label{eq:cr-abelform}
 \begin{aligned}
 b(x)-\alpha
 &=\sum_{i=1}^B\pi_{B,i}(x)\sum_{k=0}^{i-1}\delta_k\\
 &=\sum_{k=0}^{B-1}\delta_k\sum_{i=k+1}^B\pi_{B,i}(x)
 =\sum_{k=0}^{B-1}\delta_k S_k(x).
 \end{aligned}
\end{equation}
By the equal tails assumption, $u_c(t)=u(t)$ for $\mu$-almost
every $c$ and all $t$. Lemma~\ref{lem:cr-layers} therefore gives
$\beta_{\rm cpl}=\int b(z_c)\,\mu(dc)$ and $\beta_{\rm ind}=b(z)$.
When $\Gamma\ge0$, Lemma~\ref{lem:cr-tails} yields the chain
\begin{equation}\label{eq:cr-gap-chain}
 \begin{aligned}
 \Delta
 &=\int [b(z_c)-b(z)]\,\mu(dc)\\
 &=\sum_{k=0}^{B-1}\delta_k\Gamma_k\\
 &\ge\sum_{k=0}^{B-1}\delta_k[S_k(x_\star)-S_k(z)]\\
 &=b(x_\star)-b(z)\\
 &\ge\delta_0[S_0(x_\star)-S_0(z)]\\
 &=m_\alpha D_L\Gamma\ge0 .
 \end{aligned}
\end{equation}
The second inequality drops only nonnegative terms since
$x_\star\ge z$ and \eqref{eq:cr-panel-increment} holds. The step
to $b(x_\star)-b(z)$ holds for either sign of $\Gamma$.

\emph{Exact range over alternatives.}
Keep the null law, policy, $B$ and $\alpha$ fixed. For $0<u<1$ set
\begin{equation}\label{eq:cr-poly}
 F(u)=\sum_{n=1}^B\Gamma_{n-1}\lambda_n
        \frac{\pi_{n+1,\lceil n\alpha\rceil}(u)}{u(1-u)} .
\end{equation}
Since $1\le\lceil n\alpha\rceil\le n$, cancellation extends $F$
to a polynomial of degree at most $B-1$ on $[0,1]$. Combining the
exact gap with \eqref{eq:cr-panel-increment} and
\eqref{eq:cr-gini}, whenever $D_L>0$ we obtain
\begin{equation}\label{eq:cr-polyrange}
 \begin{aligned}
 \min_{[0,1]} F
 &\le \frac{\int_0^\infty F(u(t))u(t)(1-u(t))\,dt}
             {\int_0^\infty u(t)(1-u(t))\,dt}\\
 &=\frac{\Delta}{D_L}\le\max_{[0,1]} F .
 \end{aligned}
\end{equation}
For atomless $\nu$ both extrema are sharp. Fix $u\in(0,1)$ and
choose $a$ with $\nu((a,\infty))=u$. Taking $E=(a,\infty)$ in
\eqref{eq:cr-lift} gives $L(T)=\mathbf 1\{T>a\}/u$.
For this alternative $u(t)=u$ on $[0,1/u)$ and vanishes thereafter.
Hence $D_L=1-u>0$ and $\Delta/D_L=F(u)$. Interior extrema are
attained, and limits of these alternatives realize the endpoint
values arbitrarily closely. For discrete scores the same
argument gives the infimum and supremum of $F$ over attainable
upper-set masses in $(0,1)$ whenever these exist.

\emph{The decisive endpoint.}
The $n=1$ contribution to $F$ is $m_\alpha\Gamma$.
For $n\ge2$ and $\alpha\le1/2$,
$\lceil n\alpha\rceil\le n-1$, so after cancellation each remaining
term contains a factor $1-u$. For $\alpha>1/2$ we have
$\lceil n\alpha\rceil\ge2$ and the corresponding factor is $u$.
Consequently
\begin{equation}\label{eq:cr-endpoint}
 \begin{cases}
 F(1)=m_\alpha\Gamma,&\alpha\le1/2,\\
 F(0)=m_\alpha\Gamma,&\alpha>1/2 .
 \end{cases}
\end{equation}
If $\Gamma\ge0$, \eqref{eq:cr-gap-chain} gives the matching lower
bound. If $\Gamma<0$, continuity gives an interior $u$ with $F(u)<0$.
Equation~\eqref{eq:cr-lift} then produces an admissible alternative
with strictly smaller coupled power. This proves the converse and
the optimal constant. When $D_L=0$, $L=1$ almost surely and both
powers equal $\alpha$ by the rank randomization.
\end{proof}

\paragraph{The role of attainable tail masses.}
Set $B=2$, $\alpha=1/4$ and take the data-independent
profile in \eqref{eq:cr-two-step} with $a=\omega=1/2$.
Then $z=3/4$, $\Gamma_0=-1/48$ and $\Gamma_1=3/16$.
By \eqref{eq:cr-poly}, $F(u)=[\Gamma_0+\Gamma_1(1-u)]/4$.
For a fair binary score the only nontrivial mass is $1/2$,
giving $F(1/2)=7/384>0$. A uniform score admits the mass
$19/20$, giving $F(19/20)=-11/3840$. Thus a negative first
tail can coexist with uniform dominance for a discrete score.

\subsection{Sharp Bounds at Fixed Signal Strength}
\label{app:cr-fixed-signal}

For $\alpha\le 1/2$, the upper tails that approach the endpoint
$u=1$ in \eqref{eq:cr-endpoint} have $D_L=1-u\to0$.
Fixing $D_L$ lets us retain the contribution of later matches.
Define $\phi(v)=vF(1-v)$ on $[0,1]$ using \eqref{eq:cr-poly},
and let $\underline\phi$ be the greatest convex function below $\phi$.

\begin{crprop}[Fixed signal strength]\label{prop:cr-fixed-signal}
Assume $G=P_0$ and equal tails. Fix the null law, policy, $B$,
and $\alpha$. Each nondecreasing selected likelihood ratio with
$D_L=d\in(0,1)$ satisfies $\Delta\ge\underline\phi(d)$.
For atomless $\nu$, the infimum of $\Delta$ at this $d$ equals
$\underline\phi(d)$. If $\Gamma\ge0$, then
\begin{equation}\label{eq:cr-fixed-poly}
 \Delta\ge\sum_{n=1}^B
 \Gamma_{n-1}\min\{\alpha,[1-n\alpha]_+\}\,d^n .
\end{equation}
When $\Gamma\ge0$, $B\alpha\le1$, and $\nu$ is atomless,
a single upper-tail alternative attains \eqref{eq:cr-fixed-poly}.
\end{crprop}

\begin{proof}[Proof of Proposition~\ref{prop:cr-fixed-signal}]
Since $\int_0^\infty u(t)\,dt=1$, draw $t$ with density $u(t)$
and set $V=1-u(t)$. Equations~\eqref{eq:cr-gini}
and~\eqref{eq:cr-polyrange} give
\begin{equation}\label{eq:cr-fixed-moment}
 \begin{aligned}
 \mathbb E V&=\int_0^\infty u(t)(1-u(t))\,dt=d,\\
 \Delta&=\mathbb E\phi(V)
 \ge\mathbb E\underline\phi(V)
 \ge\underline\phi(d).
 \end{aligned}
\end{equation}

\emph{Attaining the convex envelope.}
At each $d$, consider the infimum of
$\sum_i w_i\phi(v_i)$ over finite probability mixtures on $[0,1]$
with $\sum_i w_i v_i=d$. Mixing two such distributions shows
that the infimum is convex in $d$. A point mass bounds it above
by $\phi(d)$, and Jensen's inequality bounds it below by
$\underline\phi(d)$. Hence it equals $\underline\phi(d)$.
Whenever three weights are positive, choose a nonzero perturbation
$b$ supported on these indices with $\sum_i b_i=\sum_i b_i v_i=0$.
Choose its sign so that $\sum_i b_i\phi(v_i)\le0$. Increasing
$s$ from zero in $w+sb$ until a weight vanishes preserves the
mean and cannot raise the objective. Repeating leaves at most two
points. If the larger point is $1$ with positive weight, the smaller
point $v_1$ lies below $d$. Replace $1$ by $v_2\in(d,1)$ with
weight $(d-v_1)/(v_2-v_1)$. Continuity gives the original value
in the limit $v_2\uparrow1$ at the same mean $d$.

For atomless $\nu$ and each $v_i<1$, choose an upper set $E_i$
of mass $1-v_i$ and put $L_i(y)=\mathbf 1\{y\in E_i\}/(1-v_i)$.
Equation~\eqref{eq:cr-lift} gives $D_{L_i}=v_i$ and power gap
$\phi(v_i)$, including the constant ratio at $v_i=0$.
Let $L=\sum_i w_i L_i$. This bounded nondecreasing function has
selected null mean one. Since $\mathbb E_0[s_h L(T)]=z>0$,
we can realize $L$ by tilting the preselection law according to
\begin{equation}\label{eq:cr-fixed-lift}
 \frac{dP_1}{dP_0}=\frac{L(T)}{\mathbb E_0 L(T)},
 \qquad
 \frac{dP_1^h}{dP_0^h}
 =\frac{zL(T)}{\mathbb E_0[s_h L(T)]}=L(T).
\end{equation}
For any two scores, all differences $L_i(y)-L_i(y')$ have
the same weak sign. Thus absolute differences add with weights
$w_i$, giving $D_L=\sum_i w_i v_i=d$. Both powers are linear
in $L$ by \eqref{eq:cr-panel-power}, so $\Delta=\sum_i w_i\phi(v_i)$.
Taking the infimum proves sharpness.

\emph{An explicit bound.}
When $\Gamma\ge0$, Lemma~\ref{lem:cr-tails} makes every
$\Gamma_k$ nonnegative. For $n\alpha<1$ the only contributing
count in Lemma~\ref{lem:cr-increment} is $j=1$, with
\begin{equation}\label{eq:cr-fixed-kernel}
 \lambda_n\pi_{n+1,1}(u)
 =\min\{\alpha,1-n\alpha\}\,u(1-u)^n .
\end{equation}
Writing $c_n=\min\{\alpha,[1-n\alpha]_+\}$, we obtain
\begin{equation}\label{eq:cr-fixed-chain}
 \begin{aligned}
 \Delta
 &=\sum_{n=1}^B\Gamma_{n-1}\delta_{n-1}\\
 &\ge\sum_{n=1}^B\Gamma_{n-1}c_n
               \int_0^\infty u(t)(1-u(t))^n\,dt\\
 &=\sum_{n=1}^B\Gamma_{n-1}c_n\,\mathbb E V^n
 \ge\sum_{n=1}^B\Gamma_{n-1}c_n\,d^n .
 \end{aligned}
\end{equation}
The first inequality keeps all terms with $n\alpha<1$.
At $n\alpha=1$ the increment vanishes. Hence $B\alpha\le1$
makes that inequality an equality. For atomless $\nu$, choosing
an upper set of mass $1-d$ as in \eqref{eq:cr-lift} makes
$V=d$ almost surely, attaining equality in every moment bound.
\end{proof}

\subsection{A Sharp Threshold for the Match Rate}
\label{app:cr-rare}

The expected number of matches alone can be misleading. In fact,
under the selected null the change in expected count satisfies
\begin{equation}\label{eq:cr-mean-count}
 \begin{aligned}
 B\int z_c\,\mu(dc)-Bz
 &=\frac{B}{z}\left(\int_0^1 z_c^2\,dc-z^2\right)\\
 &=\frac{B}{z}\int_0^1(z_c-z)^2\,dc\ge0 .
 \end{aligned}
\end{equation}
With equal tails and $G=P_0$, Theorem~\ref{thm:cr-power}
turns a nonnegative change in the probability of at least one
match into a power guarantee. The next result shows exactly
when the marginal rate alone ensures this sign.

\begin{crprop}[Sharp marginal threshold]\label{prop:cr-rare}
For $Bz\le1$, $\Gamma\ge0$, strictly if $z_c$ is nonconstant up to
Lebesgue null sets. For $B>1$ and $1/B<z<1$, the smallest possible
$\Gamma$ at fixed $z$ is
\begin{equation}\label{eq:cr-worst-first}
 (1-z)^B-\frac{1-z}{Bz}(1-1/B)^{B-1}<0 .
\end{equation}
A policy independent of the data attains this value with equal tails.
\end{crprop}

\begin{proof}[Proof of Proposition~\ref{prop:cr-rare}]
Set $w(x)=x(1-x)^B$. Then
$z\Gamma=w(z)-\int_0^1 w(z_c)\,dc$. For $B=1$ this difference
is $\int_0^1(z_c-z)^2\,dc$. For $B>1$ put $a=1/B$.
The line from $(a,w(a))$ to $(1,0)$ is tangent at $a$ since
$w'(a)=-a(1-a)^{B-1}$. Define
\begin{equation}\label{eq:cr-majorant}
 \widehat w(x)=
 \begin{cases}
  w(x),&0\le x\le a,\\
  a(1-a)^{B-1}(1-x),&a<x\le1 .
 \end{cases}
\end{equation}
For $0<x\le a$,
\begin{equation}\label{eq:cr-wcurvature}
 \begin{aligned}
 w''(x)&=B(1-x)^{B-2}[(B+1)x-2]\\
 &\le B(1-x)^{B-2}(1/B-1)<0 .
 \end{aligned}
\end{equation}
For $a<x<1$, the derivative of $x(1-x)^{B-1}$ equals
$(1-x)^{B-2}(1-Bx)<0$, hence
$w(x)/(1-x)<a(1-a)^{B-1}$. Thus $\widehat w$ is a concave
majorant. Every concave majorant must lie above the chord on
$[a,1]$, proving minimality. Since $\int_0^1 z_c\,dc=z$,
\begin{equation}\label{eq:cr-wchain}
 \begin{aligned}
 \int_0^1 w(z_c)\,dc
 &\le\int_0^1\widehat w(z_c)\,dc\\
 &\le\widehat w\left(\int_0^1 z_c\,dc\right)=\widehat w(z).
 \end{aligned}
\end{equation}
For $z\le a$, $\widehat w(z)=w(z)$, and a nonconstant profile
must put positive mass below $a$. Strict curvature there makes the
second inequality strict. A constant profile attains $\Gamma=0$.

For $a<z<1$ choose $\omega=(z-a)/(1-a)$. At a first step with
zero grant probability, sample and record $A=1$ with probability
$a$ and $A=\omega$ otherwise. At the next step grant with
probability $A$ and report $h$ exactly on a grant. This produces
\begin{equation}\label{eq:cr-two-step}
 z_c=\begin{cases}
  1,&0<c\le\omega,\\
  a,&\omega<c\le1 .
 \end{cases}
\end{equation}
The profile has mean $z$ and attains both inequalities in
\eqref{eq:cr-wchain}. Substitution yields \eqref{eq:cr-worst-first}.
All policy draws are independent of $D$, so one may take a uniform
null score and apply \eqref{eq:cr-lift}. Power then falls for some
alternative despite the strict increase in \eqref{eq:cr-mean-count}.
At $z=1$, the profile is necessarily constant almost everywhere.
\end{proof}

\paragraph{Varying the budget at a fixed policy.}
By \eqref{eq:cr-first-hit}, $\Gamma\ge0$ exactly when
$\|1-z_C\|_{L^B(\mu)}\le1-z$. The norm increases weakly with
$B$ by Jensen's inequality. At $B=1$ the condition holds by
Proposition~\ref{prop:cr-rare}. If $\mu(z_C<z)>0$, then
$\mu(z_C\le z-\eta)=p>0$ for some $\eta>0$. The norm is at
least $p^{1/B}(1-z+\eta)$, which eventually exceeds $1-z$.
Thus the budgets satisfying the condition form an initial
interval of integers. If $z_C\ge z$ almost surely, every budget
satisfies it.

\subsection{The Cost of Revealing the Score}
\label{app:cr-cost}

Return to $G=P_0$ and allow $\nu_c$ to vary with $c$. Keep the
selected data likelihood $L(T)$. The formulas below separate the
effect of changing the match rate within each threshold from that of
conditioning the score on the threshold. In this subsection
$\mathbb E_\mu$ and $\operatorname{Var}_\mu$ integrate over $C\sim\mu$.
At each $t$ suppress the argument $t$ of $u_C$ and $u$ and set
\begin{align}
 G_t&=\mathbb E_\mu[\Psi(z_C,u_C)-\Psi(z,u_C)],
 \label{eq:cr-rate-change}\\
 J_t^\circ&=\Psi(z,u)-\mathbb E_\mu\Psi(z,u_C).
 \label{eq:cr-conditioning}
\end{align}

The cost can be bounded using only the variation of the conditional
tail probabilities. Set
\begin{equation}\label{eq:cr-curvature}
 \kappa_B(z)=m_\alpha\pi_{B,1}(z)
        +[3m_\alpha-1]_+\pi_{B,2}(z),
\end{equation}
where $\pi_{1,2}=0$.

\begin{crprop}[Cost of conditioning]\label{prop:cr-cost}
For $0<z<1$, the power difference and the cost satisfy
\begin{align}
 \Delta&=\int_0^\infty(G_t-J_t^\circ)\,dt,
 \label{eq:cr-cost}\\
 J_t^\circ&\ge\kappa_B(z)\operatorname{Var}_\mu(u_C(t))\ge0 .
 \label{eq:cr-cost-bound}
\end{align}
No larger coefficient depending only on $B,z,\alpha$ works for all
policies and selected score laws. At constant $z_c=z$, coupling
cannot increase power. It strictly decreases power if the selected
null law of $L(T)$ given $C$ varies with $C$.
\end{crprop}

\begin{proof}[Proof of Proposition~\ref{prop:cr-cost}]
Add and subtract $\mathbb E_\mu\Psi(z,u_C)$ in
Lemma~\ref{lem:cr-layers}. This gives \eqref{eq:cr-cost}, since each
integrated term is bounded by $\int_0^\infty u(t)\,dt=1$.

\emph{Minimum curvature.}
Set $v_i=\min\{i/n,\alpha\}$ for $0\le i\le n$. Differentiating
\eqref{eq:cr-vn} twice by the cancellation in \eqref{eq:cr-deriv}
gives, for $n\ge2$,
\begin{equation}\label{eq:cr-concave}
 \begin{aligned}
 V_n'(u)&=n\sum_{i=0}^{n-1}\pi_{n-1,i}(u)(v_{i+1}-v_i),\\
 \frac{-V_n''(u)}{n(n-1)}
 &=\sum_{i=0}^{n-2}\pi_{n-2,i}(u)
               (2v_{i+1}-v_i-v_{i+2})\ge0 .
 \end{aligned}
\end{equation}
The inequality follows because the increments of $v_i$ are
nonincreasing. We locate a point where \emph{all} these curvatures
are minimal. First take $\alpha\le1/2$. Since $V_1(u)=\alpha u$
and $V_2(u)=\alpha u+m_\alpha u(1-u)$, their curvatures are
constant. For $n=3$ the curvature is affine in $u$, and
\begin{equation}\label{eq:cr-curv-three}
 \begin{aligned}
 -V_3''(0)/2&=3(2\min\{1/3,\alpha\}-\alpha)\\
 &\ge 3(\alpha-\min\{1/3,\alpha\})\\
 &=[3\alpha-1]_+=-V_3''(1)/2 .
 \end{aligned}
\end{equation}
Indeed $3\min\{1/3,\alpha\}\ge2\alpha$ in this range.
For $n\ge4$, $(n-2)/n\ge1/2$ gives
$v_{n-2}=v_{n-1}=v_n=\alpha$, hence $V_n''(1)=0$.
For $\alpha>1/2$ write the level explicitly as a second argument.
The identity $\min\{a,\alpha\}=a+\alpha-1+\min\{1-a,1-\alpha\}$
and the binomial complement give
\begin{equation}\label{eq:cr-mirror}
 V_n(u,\alpha)=u+\alpha-1+V_n(1-u,1-\alpha).
\end{equation}
Thus the reflected functions share a minimum of $-V_n''$ at $u=0$. With $e=1$ for $\alpha\le1/2$ and $e=0$ otherwise,
\begin{equation}\label{eq:cr-common-min}
 \begin{aligned}
 -\tfrac12\partial_u^2\Psi(z,u)
 &=\sum_{k=0}^B\pi_{B,k}(z)(-V_{k+1}''(u)/2)\\
 &\ge\sum_{k=0}^B\pi_{B,k}(z)(-V_{k+1}''(e)/2)\\
 &=\kappa_B(z)>0 .
 \end{aligned}
\end{equation}
Consequently $u\mapsto\Psi(z,u)+\kappa_B(z)u^2$ is concave.
Using $u=\mathbb E_\mu u_C$, Jensen's inequality yields
\begin{equation}\label{eq:cr-jgap}
 \begin{aligned}
 \Psi(z,u)+\kappa_B(z)u^2
 &\ge\mathbb E_\mu[\Psi(z,u_C)+\kappa_B(z)u_C^2],\\
 J_t^\circ&\ge\kappa_B(z)(\mathbb E_\mu u_C^2-u^2)\ge0 .
 \end{aligned}
\end{equation}
Conversely, set $K=\max_{v\in[0,1]}[-\partial_v^2\Psi(z,v)/2]$.
Convexity of $\Psi(z,v)+Kv^2$ in $v$ gives
$J_t^\circ\le K\operatorname{Var}_\mu(u_C(t))$ by the same
calculation. Thus a rate gain $G_t$ above this upper bound
suffices for a positive contribution at cutoff $t$.

If the conditional likelihood laws differ, some nonnegative rational
cutoff has positive variance, since countably many such tails determine
the law. Right continuity and bounded convergence keep the variance
positive on an interval to its right. For $z_c=z$, $G_t=0$ at every
level, so integration gives the strict loss.

\emph{Sharpness within the replay model.}
Take $D=T\sim\operatorname{Bernoulli}(u)$ under $P_0$, $0<u<1$.
Grant at the first step with probability $1/2$ and otherwise with
certainty at the second. For $0<\varepsilon<\min\{z,1-z\}$,
report $h$ with probability $z+\varepsilon(T-u)$ after the first
step grant and $z-\varepsilon(T-u)$ after the second step grant. Both are valid
probabilities and give $s_h(D)=z_c=z$ throughout. Choose
$P_1=P_0(\cdot\mid T=1)$, giving $L(T)=T/u$. For $0\le t<1/u$,
the two conditional tail probabilities are $u\pm d_u$ with equal
probability, where $d_u=\varepsilon u(1-u)/z$. For
$f(v)=\Psi(z,v)$ the integral form of the second difference gives
\begin{equation}\label{eq:cr-cost-limit}
 \begin{aligned}
 \frac{J_t^\circ}{\operatorname{Var}_\mu(u_C(t))}
 &=\frac{2f(u)-f(u+d_u)-f(u-d_u)}{2d_u^2}\\
 &=-\frac12\int_{-1}^1(1-|s|)f''(u+s d_u)\,ds\\
 &\longrightarrow -f''(e)/2=\kappa_B(z)
 \end{aligned}
\end{equation}
as $u\to e$. The second line follows by integrating $f''$ twice
on the intervals to either side of $u$. The limit uses continuity
of the polynomial derivative and $d_u\to0$. Thus any larger
coefficient fails for an admissible two-step agent.
\end{proof}

For the timing example in Appendix~\ref{app:cr-failure}, $C$
determines $L(T)$, so $u_C(t)\in\{0,1\}$. At both endpoints
$\Psi(x,u_C)=\alpha u_C$ for every $x$. Thus $G_t=0$ despite
the higher match rate. The entire loss comes from conditioning.

\subsection{Importance Weights and Positive Matches}
\label{app:cr-weight-power}

For a general proposal, a match affects the rank only when $r>0$.
Define $x_c=\Pr_G(H=h,r>0\mid C=c)$ in a fresh replay and
$x=\int_0^1 x_c\,dc$. Assume the likelihood ratio condition in
Theorem~\ref{thm:cr-power}.

\begin{crprop}[Weighted ranks]\label{prop:cr-weighted}
Assume that $(T,r)$ and $C$ are independent under the selected
null. Let $Q$ be the law of $(T,r)$ given a positive match under
independent replay from $G$, and let $\bar r=\mathbb E_Q r$.
Sort two independent draws from $Q$ by decreasing score, using
subscripts $+$ and $-$ in that order. Write $L_\pm=L(T_\pm)$.
Define
\begin{align}
 \Gamma_G&=(1-x)^B-\int_0^1(1-x_c)^B\,\mu(dc),
 \label{eq:cr-gammag}\\
 d_G&=\frac{\mathbb E_{Q^2}[(L_+-L_-)
              \min\{(1-\alpha)r_+,\alpha r_-\}]}{2\bar r}.
 \label{eq:cr-first-weight}
\end{align}
If $\Gamma_G\ge0$, the power difference at proposal $G$ is at
least $d_G\Gamma_G\ge0$. In particular $Bx\le1$ suffices.
\end{crprop}

\begin{proof}[Proof of Proposition~\ref{prop:cr-weighted}]
Let $\xi$ be the common selected null law of $(T,r)$ given $c$.
Since $P_0\ll G$, $0<r<\infty$ holds $P_0$-almost surely.
For $\mu$-almost every $c$ with $z_c>0$ and every bounded nonnegative $f$,
\begin{equation}\label{eq:cr-unweight}
 \begin{aligned}
 &\mathbb E_G[f(T,r)\mathbf 1\{H=h,r>0\}\mid C=c]\\
 &\quad=\int_{\{r>0\}}f(T,r)s_{h,c}(D)\,G(dD)\\
 &\quad=\int \frac{f(T,r)}{r}s_{h,c}(D)\,P_0(dD)
 =z_c\int\frac f r\,d\xi .
 \end{aligned}
\end{equation}
When $z_c=0$, positivity of $r$ on the event implies that the
left side vanishes. Taking $f=1$ gives $x_c=\eta z_c$ with
$0<\eta=\int r^{-1}d\xi=x/z<\infty$. Consequently
$\mu(dc)=x_c\,dc/x$, each positive match has law
$dQ=d\xi/(\eta r)$, and $\bar r=1/\eta$. The original has law
$r\,dQ/\bar r$ under the selected null and $L(T)r\,dQ/\bar r$
under the selected alternative, both independently of $C$.

On $n$ rows from $Q$, write $s=\sum_i r_i$. The rank allocates
mass $\alpha s$ in descending score order, splitting the last
tied block proportionally to its weights. This maximizes
\begin{equation}\label{eq:cr-alloc}
 M_n=\max_{\substack{0\le a_i\le r_i\\\sum_i a_i=\alpha s}}
                            \sum_i L_i a_i .
\end{equation}
Indeed, for every feasible allocation, integration over levels gives
\begin{equation}\label{eq:cr-alloc-upper}
 \begin{aligned}
 \sum_i L_i a_i
 &=\int_0^\infty\sum_{i:L_i>t} a_i\,dt\\
 &\le\int_0^\infty\min\left\{\alpha s,\sum_{i:L_i>t}r_i\right\}dt\\
 &\le\sum_i L_i r_i .
 \end{aligned}
\end{equation}
The rank attains the first inequality with equality at every level.
Its rejection probability for row $i$ is $a_i/r_i$. Multiplying
by the original density $L_i r_i/\bar r$ and averaging over positions
gives power $\beta_{n-1}^G=\mathbb E_{Q^n}M_n/(n\bar r)$ with
$n-1$ positive matches. The upper bound has expectation $n\bar r$.

For $N=n+1$ rows, let $a^{(-j)}$ be an optimal allocation after
deleting row $j$, extended by zero there. Each remaining row occurs
$n$ times across the deletions. Thus
$\bar a_i=n^{-1}\sum_j a_i^{(-j)}$ lies in $[0,r_i]$ and
\begin{equation}\label{eq:cr-delete-feasible}
 \sum_i\bar a_i
 =\frac{\alpha}{n}\sum_{j=1}^N\sum_{i\ne j}r_i
 =\alpha\sum_{i=1}^N r_i .
\end{equation}
Using feasibility and then identical distributions of the subpanels,
\begin{equation}\label{eq:cr-weight-inc}
 \begin{aligned}
 \beta_n^G
 &=\frac{\mathbb E_{Q^N}M_N}{N\bar r}
 \ge\frac{\mathbb E_{Q^N}\sum_i L_i\bar a_i}{N\bar r}\\
 &=\frac{\sum_{j=1}^N\mathbb E_{Q^N}M_n^{(-j)}}{nN\bar r}
 =\frac{\mathbb E_{Q^n}M_n}{n\bar r}=\beta_{n-1}^G ,
 \end{aligned}
\end{equation}
where $M_n^{(-j)}$ is the value after deletion. For $n=1$,
the averaged allocation on two rows gives each row $\alpha r_i$.
The optimum transfers $\min\{(1-\alpha)r_+,\alpha r_-\}$ from
the lower to the higher likelihood, giving $\beta_1^G-\beta_0^G=d_G$.
Equal likelihoods give zero gain. Applying
Lemma~\ref{lem:cr-tails} and \eqref{eq:cr-gap-chain} to the
positive counts with rates $x_c,x$ and powers $\beta_k^G$ proves the
bound. Proposition~\ref{prop:cr-rare} applies since $\mu(dc)=x_c\,dc/x$.
\end{proof}

The factorization $s_{h,c}(D)=g(c)q(D)$ guarantees the joint
independence used here, since $g(c)$ cancels from the selected
data law at fixed $c$. When $r$ is a function of $T$, equal tails also give
joint independence. In general, equality of the score tails leaves
the conditional distribution of the weights unspecified.

\paragraph{Equal score tails with varying weights.}
Take $B=1$ and $\alpha=1/20$. Under $P_0$ let $g,T$ be
independent fair bits. Use $P_1=P_0(\cdot\mid T=1)$.
The two pending grant probabilities are $2/5$ and $2/3$.
Report $h$ on a first-step grant if $g=0$ and on a second-step
grant if $g=1$. The two grant intervals have equal length
$2/5$, so $s_h=2/5$ and $T$ is independent of $C$ given $h$.
Set $G(g,T)=39/80$ on the diagonal and $1/80$ off it.
Then $x_c=1/2$ for selected $c$, $x=2/5$ and $\Gamma_G=1/10$.

Under the alternative $T_0=1$ and $g_0$ is fair. A matched
tie leaves rejection probability $\alpha$. For a lower replay
score, the gain is capped by $1-\alpha$. With $i=g_0$,
$j=g_1$ and $r(g,t)=1/[4G(g,t)]$, its contribution before
the grant decision is
\begin{equation}\label{eq:cr-weight-table}
 \begin{aligned}
 d_{ij}&=G(j,0)\min\{1-\alpha,\alpha r(j,0)/r(i,1)\},\\
 (d_{ij})&=\frac1{1600}\begin{pmatrix}1&1\\39&19\end{pmatrix}.
 \end{aligned}
\end{equation}
Sharing the threshold gives a match exactly when $i=j$.
Independent replay matches with probability $2/5$ in every
cell. Averaging over $i$ yields
\begin{equation}\label{eq:cr-weight-reversal}
 \begin{aligned}
 \beta_{\rm cpl}&=\alpha+\tfrac12(d_{00}+d_{11})=9/160,\\
 \beta_{\rm ind}&=\alpha+\tfrac15\sum_{i,j}d_{ij}=23/400 .
 \end{aligned}
\end{equation}
Thus $\Delta=-1/800$ despite the higher match probability.

\paragraph{A negative first tail with a positive power gap.}
Even under joint independence, weighted ranks can gain
power when $\Gamma_G<0$. Let $B=2$, $\alpha=1/2$.
Under $G$ take $T$ uniform on $(0,1)$ and $r$ independent of
$T$, equally likely to be $1/2$ and $3/2$. Define $dP_0=r\,dG$
and use the policy in \eqref{eq:cr-two-step} with $a=1/2$
and $\omega=1/10$. Thus $Q=G$, $\bar r=1$, $x=z=11/20$.
The selected probabilities of rates $1$ and $1/2$ are $2/11$
and $9/11$. Substitution in \eqref{eq:cr-gammak} gives
$\Gamma_0=-9/4400$ and $\Gamma_1=369/4400$.

For $n$ positive rows and an upper set of mass $u$,
$M_E=S_E/2+\min\{S_E,S-S_E\}/2$. With two rows the
minimum is positive only when the scores straddle the cutoff,
an event of probability $2u(1-u)$. With three rows, one row
lies alone on its side with probability $3u(1-u)$. By symmetry
and independence of the weights,
\begin{equation}\label{eq:cr-weight-symmetric}
 \begin{aligned}
 \frac{\mathbb E M_E}{n}&=\frac u2+c_n u(1-u),\quad n=2,3,\\
 c_n&=\tfrac12\mathbb E\min\{r_1,\textstyle\sum_{i=2}^n r_i\}.
 \end{aligned}
\end{equation}
Averaging over the two possible values of each weight gives
$c_2=3/8$, $c_3=15/32$. Integrating in $t$ with $u=u(t)$
gives $\beta_{n-1}^G=1/2+c_n D_L$. Summing the two
increments as in \eqref{eq:cr-gap-chain} yields
\begin{equation}\label{eq:cr-weight-no-converse}
 \frac{\Delta}{D_L}
 =c_2\Gamma_0+(c_3-c_2)\Gamma_1
 =\frac{999}{140800}>0
\end{equation}
for every nonconstant selected likelihood ratio in the class.

\section{Binary Feedback and Rare Access}
\label{app:cr-power}

\subsection{A Bound for Fresh Binary Feedback}
\label{app:cr-bit}

A test observes $D_0$ and the fact that $H_0=h$. It adaptively chooses
at most $B$ query datasets. Each query at $D$ returns a fresh Bernoulli
draw of mean $s(D)=s_h(D)$. These bits are the only information about
the selector available beyond the observed match. The test's own random
draws are independent of the query randomness. The same test must control
selective type I error at level $\alpha$ for every measurable $s$ with
$0\le s\le1$ and $\mathbb E_0 s>0$.

Let $P_1\ll P_0$ be an alternative. Suppose the true selector is $s=q/M$,
where $0\le q(D)\le q_{\max}\le1$ on the entire query domain and
$\mathbb E_j q>0$ for $j\in\{0,1\}$. The selected data laws are
$P_j^h(dD)=q(D)P_j(dD)/\mathbb E_j q$. Let $\beta^\star(u)$ be the
supremum power among randomized tests of $P_0^h$ against $P_1^h$ with
size at most $u$.

\begin{crthm}[Binary feedback]\label{thm:cr-bit}
For every test in this class, the conditional power
$\beta_{\rm bit}=\Pr_1(\text{reject}\mid H_0=h)$ satisfies
\begin{equation}
  \begin{aligned}
    \beta_{\rm bit}&\le d\,\beta^\star(\alpha/d),\\
    d&=1-(1-\alpha)(1-q_{\max}/M)^B .
  \end{aligned}
  \label{eq:cr-bit}
\end{equation}
\end{crthm}

\begin{proof}[Proof of Theorem~\ref{thm:cr-bit}]
Collect the test's internal randomness into a seed $U$. For fixed
original data $D$ and seed $U$, let $D_i^0$ denote the queries along
the all-zero branch, $N^0\le B$ their number, and $A^0$ the indicator
of rejection at its end. These are functions of $(D,U)$ since the
test has no other access to the selector. Write $\mathcal Z$ for
the event of receiving only zeros. Fresh query randomness implies
\begin{equation}\label{eq:cr-zero-path}
 \Pr\nolimits_s(\mathcal Z\mid D,U)=
       \prod_{i=1}^{N^0}(1-s(D_i^0))
       \ge (1-\sup s)^B .
\end{equation}
This also covers early stopping, with the empty product equal to one.

Let $g_0(D)=\mathbb E_U A^0$. For any measurable $E$ with
$P_0(E)>0$, use $s_\eta=\eta\mathbf 1_E$, $0<\eta<1$.
The selected null law is $P_0(\cdot\mid E)$. Uniform validity and
\eqref{eq:cr-zero-path} yield
\begin{equation}\label{eq:cr-eta-bound}
 \begin{aligned}
 \alpha
 &\ge\Pr\nolimits_{0,s_\eta}(\text{reject}\mid H_0=h)\\
 &\ge\Pr\nolimits_{0,s_\eta}(\text{reject},\mathcal Z\mid H_0=h)\\
 &=\mathbb E_{D\sim P_0(\cdot\mid E),U}
          [A^0\Pr\nolimits_{s_\eta}(\mathcal Z\mid D,U)]\\
 &\ge(1-\eta)^B\mathbb E_0[g_0(D)\mid D\in E].
 \end{aligned}
\end{equation}
Letting $\eta\downarrow0$ shows that $\{g_0>\alpha\}$ has null
probability zero, since taking this set as $E$ would contradict the
bound. The same conclusion holds under $P_0^h$ and $P_1^h$ by
absolute continuity.

For the true $s=q/M$, let $\varphi(D)$ be the rejection probability
given the selected original data. On seeds with $A^0=0$, no rejection
can occur on $\mathcal Z$. Thus
\begin{equation}\label{eq:cr-bit-cap}
 \begin{aligned}
 1-\varphi(D)
 &\ge\mathbb E_U[(1-A^0)\Pr\nolimits_s(\mathcal Z\mid D,U)]\\
 &\ge(1-g_0(D))(1-q_{\max}/M)^B\\
 &\ge(1-\alpha)(1-q_{\max}/M)^B=1-d .
 \end{aligned}
\end{equation}
It follows that $0\le\varphi/d\le1$ almost surely, and that
$\mathbb E_{P_0^h}[\varphi/d]\le\alpha/d$. Applying the definition
of the optimal power at this size gives
\begin{equation}\label{eq:cr-bit-roc}
 \beta_{\rm bit}
 =d\,\mathbb E_{P_1^h}[\varphi/d]
 \le d\,\beta^\star(\alpha/d)\le d .
\end{equation}
This establishes \eqref{eq:cr-bit} for every adaptive query rule
in the stated class.
\end{proof}

At fixed $B$, $d\to\alpha$ as $M$ grows. Since $u\le\beta^\star(u)\le1$,
the bound tends to $\alpha$. The argument uses two features of the
query model. Independent randomness gives the lower bound on the
probability of all-zero answers. Uniform finite-sample validity permits
the selectors $s_\eta$ for arbitrarily small $\eta$. Restricting the
selector family can exclude these alternatives to the true selector.
Pointwise asymptotic validity gives no such constraint at fixed $B$.

\subsection{Removing the Cost of Rare Access}
\label{app:cr-separation}

Consider the rare access model of Theorem~\ref{thm:cr-valid}.
Every potential history has $A=1/M$. At each history where access
has positive probability, the conditional chance of reporting $h$
given a grant is $q(D)$, integrating over the grant transition
and the entire suffix. Equation~\eqref{eq:cr-access-factor}
gives $s_h(D)=q(D)/M$ and $s_{h,c}(D)=q(D)$ for each selected $c$.
With $G=P_0$, independent replay thus matches with probability
$\mathbb E_0 q/M$, while coupled replay matches with probability
$\mathbb E_0 q$.

A simpler policy with the same interface attains the same rank law here.
Run the original policy through steps with $a_t=0$, force the access
branch at the first $a_t>0$, and then resume the policy. Such a step
exists almost surely since $A>0$. Each replay matches with probability
$q(D)$, though the logs can differ from coupled replay. The separation
below measures the value of the additional access information at equal
run counts.

\begin{crcor}[Binary queries]\label{cor:cr-bit-gap}
In the model above take $G=P_0$ and fix $q,P_0,P_1,B,\alpha$
as $M$ varies. Assume the likelihood ratio condition of
Theorem~\ref{thm:cr-power} with $D_L>0$.
Let $\rho=\mathbb E_0 q$, $\chi_B=b(\rho)-\alpha$ with $b$ from
\eqref{eq:cr-abelform}, and $\beta_{\rm bit}^{\sup}(M)$ be the
supremum over the tests of Theorem~\ref{thm:cr-bit}. Then
\begin{align}
 \lim_{M\to\infty}[\beta_{\rm cpl}-\beta_{\rm bit}^{\sup}(M)]
 &=\chi_B,\label{eq:cr-separation}\\
 \chi_B&\ge m_\alpha D_L S_0(\rho)>0 .
 \label{eq:cr-separation-lower}
\end{align}
A sufficient finite-budget condition for strict separation is
\begin{equation}\label{eq:cr-Mcut}
 M>\frac{q_{\max}}{1-(1-\chi_B/(1-\alpha))^{1/B}} .
\end{equation}
\end{crcor}

\begin{proof}[Proof of Corollary~\ref{cor:cr-bit-gap}]
Here $z_c=\rho\mathbf 1\{c\le1/M\}$ and $z=\rho/M$. The selected
threshold always has $z_c=\rho$, and the selected laws are independent
of $M$. Hence $\beta_{\rm cpl}=b(\rho)$ and
$\beta_{\rm ind}=b(\rho/M)$. All terms in \eqref{eq:cr-abelform}
are nonnegative, so
\begin{equation}\label{eq:cr-chi}
 \begin{aligned}
 1-\alpha\ge\chi_B
 &=\sum_{k=0}^{B-1}\delta_k S_k(\rho)
 \ge\delta_0 S_0(\rho)\\
 &=m_\alpha D_L[1-(1-\rho)^B]>0 .
 \end{aligned}
\end{equation}
The test rejecting with constant probability $\alpha$ is feasible for
the binary class. Combining this fact with \eqref{eq:cr-bit-roc} yields
\begin{equation}\label{eq:cr-bit-sandwich}
 \begin{aligned}
 \chi_B
 &\ge\beta_{\rm cpl}-\beta_{\rm bit}^{\sup}(M)\\
 &\ge b(\rho)-d\,\beta^\star(\alpha/d)\\
 &\ge \chi_B-(1-\alpha)[1-(1-q_{\max}/M)^B].
 \end{aligned}
\end{equation}
The last line tends to $\chi_B$. It is positive precisely when
$(1-q_{\max}/M)^B>1-\chi_B/(1-\alpha)$. Both sides are nonnegative
and $\chi_B>0$, so taking the $B$th root and rearranging gives
\eqref{eq:cr-Mcut}.
\end{proof}

\begin{crcor}[Query complexity]\label{cor:cr-query-rate}
Under the assumptions of Corollary~\ref{cor:cr-bit-gap}, let the
budget $B$ vary with $M$. Write $\beta_{\rm bit}^{\sup}(B,M)$ for
the supremum of binary power and set $\delta_0=m_\alpha D_L$. For all
$B\ge1$ and $M\ge1$,
\begin{equation}\label{eq:cr-query-rate}
 \begin{aligned}
 \delta_0[1-(1-\rho/M)^B]
 &\le \beta_{\rm bit}^{\sup}(B,M)-\alpha\\
 &\le (1-\alpha)[1-(1-q_{\max}/M)^B].
 \end{aligned}
\end{equation}
Thus the optimal excess power is $\Theta(\min\{B/M,1\})$.
For every fixed $0<\varepsilon<\delta_0\rho$, reaching power
at least $\alpha+\varepsilon$ requires $\Theta(M)$ binary queries.
One coupled replay suffices.
\end{crcor}

\begin{proof}[Proof of Corollary~\ref{cor:cr-query-rate}]
Query $B$ independent draws from $P_0$ and rank the original
among the matches using \eqref{eq:cr-p}. For every admissible
selector $s$, conditional on the matching indices, the original
and the matches are i.i.d.\ under the null with law
$s\,dP_0/\mathbb E_0s$. The randomized rank is therefore exact.
At $s=q/M$ this test attains $b(\rho/M)$. Keeping the first
term of \eqref{eq:cr-abelform} gives the lower bound in
\eqref{eq:cr-query-rate}. The upper bound follows from
\eqref{eq:cr-bit-roc} by subtracting $\alpha$.

Set $v=B/M$. The exponential bound, concavity of
$v\mapsto 1-e^{-\rho v}$ on $[0,1]$, and monotonicity beyond
one give
\begin{equation}\label{eq:cr-query-constants}
 \begin{aligned}
 \delta_0(1-e^{-\rho})\min\{v,1\}
 &\le \delta_0(1-e^{-\rho v})\\
 &\le \beta_{\rm bit}^{\sup}(B,M)-\alpha\\
 &\le (1-\alpha)\min\{q_{\max}v,1\},
 \end{aligned}
\end{equation}
where the last step uses the union bound. Hence the minimum
binary budget $B_\varepsilon$ attaining the target satisfies
\begin{equation}\label{eq:cr-query-target}
 \frac{M\varepsilon}{(1-\alpha)q_{\max}}
 \le B_\varepsilon
 \le \left\lceil\frac{M}{\rho}
 \log\frac{\delta_0}{\delta_0-\varepsilon}\right\rceil .
\end{equation}
Indeed, the independent rank attains at least
$\alpha+\delta_0(1-e^{-\rho B/M})$.
With one coupled replay, a match occurs with probability $\rho$
and adds $\delta_0$ to conditional power. The resulting power
is $\alpha+\rho\delta_0$ for every $M$.
\end{proof}

\paragraph{Gaussian example.}
Let $D=(Z,X)$ with $Z\sim\mathcal N(\mu,1)$ and $X$ an independent
fair bit. Use $T(D)=Z$, $\mu=0$ under $P_0$, and $\mu=1.5$ under $P_1$.
Set
\begin{equation}
  q(y,x)=
  \begin{cases}
    0.05 & y\le0,\\
    0.10 & y>0,\ x=0,\\
    0.50 & y>0,\ x=1 .
  \end{cases}
  \label{eq:cr-q}
\end{equation}
With $G=P_0$ the match probability is
$\mathbb E_0 q=(0.05+0.30)/2=0.175$.
The number $N_{\rm hit}$ of matching replays is
$\operatorname{Binomial}(B,0.175)$, independently of $Z_0$.
Given $N_{\rm hit}=k$ and $Z_0=y$, the count $N_>$ of higher matching
scores is $\operatorname{Binomial}(k,p_\infty(y))$. Integrating out
$R$ gives the rejection probability
\begin{equation}
  b_k(y)=\mathbb E\!\left[
    [\alpha(k+1)-N_>]_0^1\mid N_{\rm hit}=k,Z_0=y
  \right].
  \label{eq:cr-bk}
\end{equation}
For $k\ge1$, the clipped function decreases at least once as $N_>$
runs from zero to $k$. The success probability $p_\infty(y)$
decreases strictly from one to zero with $y$, so $b_k$ increases
strictly. The selected likelihood ratio is proportional to
$\exp(1.5y-1.125)$ since $q$ cancels. Thus $D_L>0$ and
Corollary~\ref{cor:cr-bit-gap} applies.

\paragraph{Numerical evaluation.}
For $Z\sim\mathcal N(\mu,1)$ let $\Phi$ denote the standard normal
distribution function. The mean of $q$ is
$\rho_\mu=0.05\Phi(-\mu)+0.30\Phi(\mu)$. At a positive cutoff $y$,
the selected tail is $0.30\Phi(\mu-y)/\rho_\mu$.
Take $B=65$, $\alpha=0.05$, $M=64$, and $q_{\max}=0.5$.
The likelihood ratio test at level $\alpha/d$ rejects above the
selected null quantile $1.49145$ (rounded). Its power times $d$ gives
the bound $22.89\%$ in Theorem~\ref{thm:cr-bit}.
For coupled replay, average \eqref{eq:cr-bk} over $N_{\rm hit}$ and integrate
over $20{,}000$ equal-probability intervals of the selected alternative.
The left and right sums are $24.3465\%$ and $24.3496\%$ in double precision.
Both calculations allow 65 new runs in addition to the original.
We also integrate the conditional powers against the selected
alternative density by Gauss--Legendre quadrature on $[-12,0]$
and $[0,14]$. With both 64 and 128 nodes per interval, we obtain
$24.34805\%$ for coupled replay and $5.53577\%$ for independent
replay. The gap is $18.8123$ percentage points.
With $D_L\simeq0.613524$ and $\Gamma\simeq0.836957$,
Theorem~\ref{thm:cr-power} guarantees $2.5675$ points and
\eqref{eq:cr-fixed-poly} guarantees $7.3265$ points.
The intermediate bound $b(x_\star)-b(z)$ in
\eqref{eq:cr-gap-chain} is exact since $z_C=\rho$ almost surely
under selection. The direct null proposal here differs from the mixture used in
Appendix~\ref{app:cr-controls}.

\subsection{More Matches Can Reduce Power}
\label{app:cr-failure}

Take $D=(X,U)$ with $\Pr_0(X=1)=1/2$, $\Pr_1(X=1)=0.9$, and an
independent $U\sim\operatorname{Unif}(0,1)$ under both laws. Set
$T(D)=X+U$ and $G=P_0$. For $M>2$, the agent has two opportunities
with $a_1=1/M$ and $a_2=1/(M-1)$ while access is pending.
Each first access time has mass $1/M$, giving $A=2/M$.
At step one a grant leads to $h$ exactly when $X=0$. At step two
a grant leads to $h$ exactly when $X=1$. Thus $s_h(D)=1/M$ for every
dataset. Selection alone leaves both data laws unchanged.

\paragraph{Coupled replay.}
Given $H=h$, the threshold identifies the signal,
\begin{equation}
  X=\mathbf 1\{C>1/M\},\qquad 0<C\le2/M .
  \label{eq:cr-reveal}
\end{equation}
Every replay accesses, and half match in expectation. All matches
share $X_0$, so only the independent uniforms determine the rank.
Under either hypothesis the rank is uniform after randomization.
Power is exactly $\alpha$ for every $B$.

\paragraph{Independent replay.}
Here $N_{\rm hit}\sim\operatorname{Binomial}(B,1/M)$. Count the original among the $n=N_{\rm hit}+1$ matches.
Under the null, the number $N_1$ of these rows with $X=1$ has law
$\operatorname{Binomial}(n,1/2)$ given $n$. All such rows outrank the remaining rows. The randomized test allocates
$\alpha n$ units of rejection probability across the $n$ possible
positions of the original, assigning $\min\{N_1,\alpha n\}$ to
the higher group. The alternative
multiplies the likelihood of the original by $1.8$ on $X=1$ and
by $0.2$ on $X=0$. The conditional power is therefore
\begin{equation}
  0.2\alpha+\frac{1.6}{n}\,
  \mathbb E_0[\min\{N_1,\alpha n\}\mid n].
  \label{eq:cr-fresh-power}
\end{equation}
Since $\min\{N_1,\alpha n\}\ge\alpha N_1$ with strict inequality
for $0<N_1<n$, averaging over $n$ gives power above $\alpha$ for
every $B\ge1$. At $B=65$, $M=64$, and $\alpha=0.05$, the power is
$6.5976\%$ compared with $5\%$ for coupled replay.

\paragraph{Forcing the first grant.}
With the same reporting rule, forcing the first positive opportunity
and retaining \eqref{eq:cr-weight} can inflate type I error.
Take $B=1$ and $\alpha\le1/2$. The forced replay matches with
probability $1/2$ and then has $X=0$. With no match, the test rejects
with probability $\alpha$. Given a match, the rejection probability is
$2\alpha$ for $X_0=1$ and $\alpha$ for $X_0=0$. Under the selected
null these cases are equally likely. The overall rejection probability
is $5\alpha/4$.

\section{Controls with the Same Policy Access}
\label{app:cr-controls}

\subsection{Perturbing the Access Probabilities}
\label{app:cr-perturb}

\paragraph{A varying access time.}
Use the Gaussian model and reporting rule in \eqref{eq:cr-q}. In the
single-stage simulation, let $\lambda_t(Z)$ be the masses of a logistic
distribution with location $Z$ and scale $0.15$ in the six intervals cut
by $-1,0,1,1.5,2$. Set $M=64$. Before each pending decision the controller
observes a fresh independent fair sign $\xi_t\in\{-1,1\}$. Its conditional
access probability is
\begin{equation}
  \begin{aligned}
    \bar a_t&=\frac{\lambda_t(Z)}{M-\sum_{j<t}\lambda_j(Z)},\\
    a_t&=\bar a_t+\epsilon\,\xi_t\bar a_t(1-\bar a_t).
  \end{aligned}
  \label{eq:cr-hazards}
\end{equation}
Take $\epsilon=0.8$ for one stage. After a grant the
agent reports $h$ with probability $q(Z,X)$ at every history.
Averaging over the signs gives first access mass $\lambda_t(Z)/M$ at step
$t$ by telescoping the survival probabilities. Thus $\mathbb E[A\mid D]=1/M$,
although $A$ varies across potential histories.

\paragraph{Changing the access odds.}
For a fixed multiplier $\kappa>0$, replace $a_t$ by
$\kappa a_t/[1+(\kappa-1)a_t]$ until the first access. Keep the conditional
transition laws and the subsequent policy unchanged. For each matching
row, including the original, multiply $r(D_i)$ by
\begin{equation}
  \frac{1}{\kappa}
  \prod_{t\le\tau_i}\big[1+(\kappa-1)a_t^{(i)}\big],
  \label{eq:cr-odds}
\end{equation}
where $\tau_i$ is its first access time. This is the ratio of the original
to the modified path likelihood. Each no-access step contributes the
bracketed factor and the grant contributes that factor divided by $\kappa$.
Nonmatches retain zero weight. The rank argument applies without a shared
threshold.

\paragraph{Paired comparison.}
For new rows, all methods draw a fair bit $X$ independently of $Z$,
which follows an equal mixture of
$\mathcal N(0,1)$ and $\mathcal N(1.5,1)$. This gives
$r(D)=2/[1+\exp(1.5Z-1.125)]$. We use $B=65$ and $\alpha=0.05$.
We draw each original from the selected alternative, pairing methods
on the same original and proposed data. Over $30{,}000$ trials,
independent replay, coupled replay, and odds multiplication with $\kappa=4M$ yield power estimates
of $8.11\%$, $32.31\%$, and $32.27\%$, respectively. The paired difference
between coupled replay and odds multiplication is $0.037$ percentage
points. Its $95\%$ Monte Carlo interval is $[-0.196,0.271]$, using
$1.96$ times the standard error of the paired differences. This comparison
charges one run per trajectory with exact local probabilities supplied
by the simulator.

\paragraph{Three ordered grants.}
In a separate simulation, each of three stages has ten opportunities
and $M=4$. Use nine equally spaced cuts
from $-1.5$ to $3$, logistic scale $0.4$, and successive locations $Z$,
$1.5-Z$, and $Z$. Use a common amplitude
$\epsilon\in\{0,0.4,0.8\}$ in \eqref{eq:cr-hazards}. Independent stage randomness
gives a joint grant probability of $1/64$. After all three grants, the
agent reports $h$ with probability $q(Z,X)$. Coupled replay uses one threshold
per stage. The odds control uses the product of \eqref{eq:cr-odds} across
stages with $\kappa=8$. With $20{,}000$ selected alternative runs per
amplitude, the corresponding power differences in percentage points favor
coupled replay by $3.69\pm0.37$, $1.74\pm0.38$, and $0.72\pm0.40$.
The margins are paired $95\%$ Monte Carlo half-widths.

In each setting, the reported multiplier attained the highest estimated
power among seven fixed values. The intervals describe individual
comparisons and do not adjust for this search. The single-stage
multipliers divided by $M$ were $0.5,1,2,4,8,16,64$. For three stages
they were $0.5,1,2,3,4,8,16$ using the per-stage value $M=4$.

\subsection{Power of Forcing the First Grant}
\label{app:cr-force}

\paragraph{What the shared threshold reveals.}
In \eqref{eq:cr-hazards}, averaging the grant rate over signs
hides its dependence on the data. On a potential history of the
first stage, independence of the signs gives
\begin{equation}\label{eq:cr-sign-variance}
 \begin{aligned}
 1-A&=(1-1/M)\prod_t(1-\epsilon\xi_t\bar a_t),\\
 \operatorname{Var}(A\mid Z)
 &=(1-1/M)^2\left[\prod_t(1+\epsilon^2\bar a_t^2)-1\right].
 \end{aligned}
\end{equation}
Indeed, the first line factors each survival probability.
Squaring and taking expectations gives the second line.
Write $C_1$ for the first threshold. Given $Z$, the random draws for later
stages and the reporting draw are independent of $(A,C_1)$.
Selection thus restricts $C_1$ to $(0,A]$ and weights each
history by $A$. Integrating $c$ over this interval gives
\begin{equation}\label{eq:cr-sign-mean}
 \mathbb E[C_1\mid Z,H=h]
 =\frac{\mathbb E[A^2\mid Z]}{2\mathbb E[A\mid Z]}
 =\frac M2\mathbb E[A^2\mid Z].
\end{equation}

For $\epsilon>0$ this mean varies with $Z$. To see this,
merge two baseline hazards $b,d$ into $w=b+d-bd$, keeping
their joint survival fixed. All merged hazards are at most
$1/M\le1/4$. For positive $b,d$,
\begin{equation}\label{eq:cr-sign-merge}
 \begin{aligned}
 &1+\epsilon^2 w^2-(1+\epsilon^2b^2)(1+\epsilon^2d^2)\\
 &\quad=\epsilon^2bd[2(1-b-d)+(1-\epsilon^2)bd]>0 .
 \end{aligned}
\end{equation}
For finite $Z$ every interval has positive mass, so repeated
merges bound the product in \eqref{eq:cr-sign-variance}
strictly below $1+\epsilon^2/M^2$. As $Z\to\infty$ the last
interval takes all the mass in the limit and the product
approaches this bound. Continuity and full support of the
selected $Z$ prove dependence. Since $T=Z$, the score tails
differ across thresholds.

\paragraph{Removing variation in the grant decisions.}
Suppose the probability of completing all required grants
is a constant $a>0$ given $D$. Each stage has a positive
opportunity almost surely, and every completed history
reports $h$ with the same probability $q(D)$ given $D$.
The assumptions apply to both simulations, with $a=1/64$.
A replay can force the first positive opportunity at each
stage, sample the conditional transitions and then run
the reporting rule. Write $\rho=\mathbb E_0 q>0$.

\begin{crprop}[Forced grants]\label{prop:cr-force}
Under these assumptions, forcing with weights
\eqref{eq:cr-weight} gives an exact rank given $H_0=h$.
For every fixed $G$ and $B$ under the likelihood ratio
condition of Theorem~\ref{thm:cr-power}, its power is at least
that of coupled replay and of each fixed odds multiplier.
\end{crprop}

\begin{proof}[Proof of Proposition~\ref{prop:cr-force}]
The selected null data law is $q\,dP_0/\rho$. In a forced
proposal row, let $Y$ indicate reporting $h$. Its joint
law at $Y=1$ is $q\,dG$. On these reduced observations the
selected original has density $rY/\rho$ relative to a proposal
row. Hiding its position and randomizing within score blocks
as in Appendix~\ref{app:cr-rank} gives an exact rank.

To compare powers, draw $n=B+1$ rows $D_i$ from $G$.
Given the data, draw independent $Y_i$ with means $q(D_i)$
before simulating grants. This preserves the law of every
match indicator because reporting has the same probability
after every completed history. Let $\mathcal F$ contain
just the data and these draws. For each proposal mechanism
let $I_i$ indicate that row $i$ completes its grants.
Use the following weights, with $R_i$ the product of
\eqref{eq:cr-odds} over stages on completed paths and zero
elsewhere,
\begin{equation}\label{eq:cr-forced-rows}
 \begin{aligned}
 W_i^{\rm f}&=a r(D_i)Y_i,\\
 W_i^{\rm cpl}&=r(D_i)Y_i I_i^{\rm cpl},\\
 W_i^{\rm odds}&=r(D_i)Y_i I_i^{\rm odds} R_i .
 \end{aligned}
\end{equation}
The common factor $a$ cancels in the forced rank. Under
coupling, each row has its original marginal grant law.
For the odds control, $R_i$ restores the original probability
of each completed path. Hence for $j\in\{\mathrm{cpl},\mathrm{odds}\}$,
\begin{equation}\label{eq:cr-grant-projection}
 \begin{aligned}
 \mathbb E[I_i^{\rm cpl}\mid\mathcal F]
 &=\mathbb E[I_i^{\rm odds}R_i\mid\mathcal F]=a,\\
 \mathbb E[W_i^j\mid\mathcal F]&=W_i^{\rm f}.
 \end{aligned}
\end{equation}
All three panels use the normalizer $z=a\rho$. For forcing,
the density above gives \eqref{eq:cr-panel-tilt} after tilting
by $L$. For odds multiplication the path correction gives the
same density, and for coupling the argument applies to the
vector of shared thresholds. Since $M_E$ is the minimum of
two linear functions of the weights, conditional Jensen and
\eqref{eq:cr-panel-power} yield
\begin{equation}\label{eq:cr-grant-jensen}
 \begin{aligned}
 nz\,\beta_j
 &=\int_0^\infty
   \mathbb E\big[\mathbb E[M_{E_t}(W^j)\mid\mathcal F]\big]\,dt\\
 &\le\int_0^\infty
   \mathbb E M_{E_t}(\mathbb E[W^j\mid\mathcal F])\,dt\\
 &=\int_0^\infty\mathbb E M_{E_t}(W^{\rm f})\,dt
 =nz\,\beta_{\rm f}.
 \end{aligned}
\end{equation}

In the Gaussian simulations, take any nontrivial likelihood
cutoff. With positive probability exactly two $Y_i$ equal
one and their scores straddle the cutoff. For $\epsilon>0$,
all positive signs raise each stage boundary above $1/M$
and all negative signs lower it below $1/M$. Shared thresholds
near $1/M$ therefore allow either row to be the sole match
with positive conditional probability. Each finite positive
odds multiplier also allows both outcomes. Consequently
$S_{E_t}-\alpha S$ takes both signs given $\mathcal F$,
making Jensen's inequality strict on this event. Such
cutoffs fill an interval, proving a strict power gain.
At $\epsilon=0$ coupled access is certain on every replay
given a selected original, so the forced and coupled ranks
coincide.
\end{proof}

\paragraph{Paired power differences.}
We compared forced and coupled ranks on $160{,}000$ new
selected alternatives per setting, using seed $20261219$.
For each original stage, draw $\tau$ with masses $\lambda_t$.
Conditioning on survival before $\tau$ and a grant at $\tau$
gives probabilities $(1-\epsilon\bar a_t)/2$ of a positive sign
for $t<\tau$ and $[1+\epsilon(1-\bar a_\tau)]/2$ at $\tau$.
Sample the threshold from \eqref{eq:cr-posterior}.
The two methods share proposed data and reporting draws.
We integrate out the fair bit and the rank randomization.
The gain from forcing is $2.014\pm0.096$ percentage points
for one stage. For three stages at $\epsilon=0,0.4,0.8$ it is
zero, $2.277\pm0.089$, and $4.897\pm0.124$ points, respectively,
with paired $95\%$ Monte Carlo half-widths.
When reporting depends on the grant time, the reduced
density can change, as in Appendix~\ref{app:cr-failure}.

\subsection{A Match at the Second Opportunity}
\label{app:cr-window}

When only a later grant leads to a match, increasing the odds
of access at every step can make the agent miss that opportunity. Consider two opportunities on every
pending path, at steps that may depend on the data. The grant
probabilities are $p$ at the first and $p/(1-p)$ at the second,
with $0<p<1/2$. Only a first grant at the second opportunity
can yield $h$, with conditional probability $q(D)$ at every
such history. Thus $s_h(D)=p q(D)$. Write $\rho=\mathbb E_0 q>0$
and let $\beta_{\rm odds}(\kappa)$ denote power with the same
odds multiplier $\kappa$ at both opportunities.

\begin{crprop}[Optimal fixed multiplier]\label{prop:cr-window}
Take $G=P_0$ and assume the selected likelihood ratio condition
of Theorem~\ref{thm:cr-power} with $D_L>0$. Define
\begin{equation}\label{eq:cr-window-opt}
 \begin{aligned}
 \kappa_\star&=\sqrt{(1-p)(1-2p)}/p,\\
 p_\star&=\frac{1-p}{(\sqrt{1-p}+\sqrt{1-2p})^2}.
 \end{aligned}
\end{equation}
For every $B\ge1$ and $0<\alpha<1$, $\kappa_\star$ uniquely
maximizes power among fixed multipliers, and
\begin{equation}\label{eq:cr-window-separation}
 \beta_{\rm odds}(\kappa_\star)=b(\rho p_\star)
 <b(\rho)=\beta_{\rm cpl}.
\end{equation}
\end{crprop}

\begin{proof}[Proof of Proposition~\ref{prop:cr-window}]
The two grant intervals are $(0,p]$ and $(p,2p]$ on every
pending path. By \eqref{eq:cr-posterior}, selection puts $C$ in
the second interval. Each replay reaches the second opportunity,
obtains access there, and matches with probability $q(D)$.
For each selected $c$, the matched null data law is $qP_0/\rho$.
This gives power $b(\rho)$ by \eqref{eq:cr-abelform}.

Under odds multiplication, the probability of passing the first
opportunity and obtaining access at the second is
\begin{equation}\label{eq:cr-window-rate}
 p_\kappa=\frac{1-p}{1-p+\kappa p}
           \frac{\kappa p}{1-2p+\kappa p}.
\end{equation}
The correction in \eqref{eq:cr-odds} is $p/p_\kappa$ for every
match, including the original, so it cancels in the rank.
The replay match probability is $\rho p_\kappa$ and the matched
null law remains $qP_0/\rho$. Hence
$\beta_{\rm odds}(\kappa)=b(\rho p_\kappa)$.
Writing $v=\kappa p$ gives
\begin{equation}\label{eq:cr-window-square}
 \begin{aligned}
 \frac{1-p}{p_\kappa}
 &=v+2-3p+\frac{(1-p)(1-2p)}{v}\\
 &\ge(\sqrt{1-p}+\sqrt{1-2p})^2.
 \end{aligned}
\end{equation}
Equality holds exactly at $v=\sqrt{(1-p)(1-2p)}$, giving
$p_\kappa\le p_\star<1$. For $0\le x<y\le1$,
\begin{equation}\label{eq:cr-window-gap}
 \begin{aligned}
 b(y)-b(x)
 &=\sum_{k=0}^{B-1}\delta_k[S_k(y)-S_k(x)]\\
 &\ge m_\alpha D_L[(1-x)^B-(1-y)^B]>0
 \end{aligned}
\end{equation}
by \eqref{eq:cr-panel-increment} and \eqref{eq:cr-gini}.
Strict monotonicity gives the unique optimum. Taking
$x=\rho p_\star$ and $y=\rho$ gives the power gap.
\end{proof}

With $p=1/64$, $B=65$, $\alpha=0.05$ and the Gaussian model
in \eqref{eq:cr-q}, we obtain $\kappa_\star\approx62.498$
and $p_\star\approx0.252004$. We average \eqref{eq:cr-bk}
over the binomial count and integrate against the selected
alternative density on each side of zero. The resulting powers
are $24.34805\%$ for coupling and $12.00436\%$ for the best
fixed multiplier, a gap of $12.34369$ percentage points.
A controller that knows which opportunity can yield $h$
can skip the first grant and force the second. This reproduces
the coupled rank law.
\section{Experimental Protocol}
\label{app:cr-experiments}

\subsection{Selection Tasks and Estimands}
\label{app:cr-study-design}

\paragraph{Where does a match become rare?}
In the single-stage experiment, $Z\sim\mathcal N(\delta,1)$,
$\delta\in\{0,1.5\}$, and $X$ is an independent fair bit.
We draw originals conditional on $H_0=h$ using
\eqref{eq:cr-q} and \eqref{eq:cr-hazards}. We vary
$M\in\{1,4,16,64,256\}$ with $30{,}000$ selected runs per
$(M,\delta)$. The three-stage design in
Appendix~\ref{app:cr-perturb} requires three ordered grants, each
with probability $1/4$ upon reaching its stage. We use $20{,}000$ selected runs
per amplitude and mean. The joint access probability equals
that of the single stage at $M=64$. We compare methods within
each design since the distributions of grant times differ.
The timing oracle in Table~\ref{tab:cr-power} draws each grant
time $t$ from the stage's marginal law $\lambda_t(Z)$ and
retains the original times for row zero. Each stage contributes
the weight factor $a_t\prod_{j<t}(1-a_j)/\lambda_t(Z)$.

At $M=64$ we also vary one mechanism at a time. Increasing the
logistic scale to $10^6$ makes the grant time nearly independent
of $Z$. Dividing the access mass by 16 for $Z<1.9$ makes access
informative about the score. Moving the factor $1/M$ from access
to the final reporting probability keeps $s_h(D)=q(D)/M$
fixed and makes access certain. This last control isolates failures
after access. We use forced grants only in the simulator
under the conditions of Appendix~\ref{app:cr-force}. Their
validity can fail outside these conditions
(Appendix~\ref{app:cr-failure}).

\paragraph{Source split.}
The agent evaluation uses source tables from the verified
QRData \citep{liu2024qrdata} and DAEval \citep{hu2024infiagent}
splits of \citet{nie2026dsgym}. Questions sharing a source
stay together, including duplicates across benchmarks. Within
each source we take the lexicographically first table and numeric
non-identifier column for which a median split gives at least ten
complete values per group. We drop rows missing that column
and fix the row order. We shuffle eligible sources within
benchmarks (seed 26145) and alternate between lists, exhausting
the longer list last. We reserve the first 30 sources for
development and up to 30 remaining sources for testing.
The DABstep payments workspace \citep{egg2025dabstep}
forms a separate transfer test. All its questions share one
source.

\paragraph{Generating the outcomes.}
To let the agent choose which table to open, we give it eight
outcome tables with distinct credentials. Let $v_\star$ be the normalized contrast comparing
rows above the median to the remaining rows. Before each
analysis, independently draw eight signs $d_j$ uniformly from
$\{-1,1\}$ and outcomes
$Y_j\sim\mathcal N(\delta d_jv_\star,I_n)$, $j=1,\ldots,8$.
We generate 16 independent workspaces for each source and
$\delta\in\{0,1.5\}$. The agent sees the original covariates
and the mean of each outcome within each quartile of the
chosen column. The agent must compare a cohort
with its complement. It uses SQL and Python to choose the
outcome, cohort and direction. We withhold the
signs and the generating rule from the prompt.

\paragraph{Replaying a selected report.}
For outcome $j$ the executor requires the corresponding
credential and two nonempty groups. It normalizes the signed contrast of
group means to unit length and computes $v^\top Y_j$. We hold the other seven
outcomes fixed, regenerate $Y_j$ by \eqref{eq:cr-gauss}
conditional on its residual, and update all summaries.
The agent starts with the original prompt and a clean workspace.
Programs match on the fields in Section~\ref{sec:cr-target}.
Timeouts count as failures.

\paragraph{Denominators.}
For each policy, selective Type~I error pools all eligible
reports under the global null. Under the alternative the
signed effect is $1.5d_j v^\top v_\star$. We pool power over
positive effects and separately report power at
$v=d_jv_\star$. We give counts for each stratum and leave
empty strata unestimated. Over \emph{all} original attempts
we also measure valid submissions, eligibility and the frequency
of rejecting a correctly directed alternative. This last rate
captures how often the agent finds a signal and the test detects it.

\subsection{Comparisons at a Fixed Replay Budget}
\label{app:cr-comparisons}

\paragraph{Common inputs.}
Independent, coupled, shared-seed and odds-based replay mix $\mathcal N(0,1)$ and $\mathcal N(1.5,1)$ in equal parts,
with $r(D)=2/[1+\exp(1.5Z-1.125)]$. We pair the sampled
datasets across methods using this law. Two independent replay
controls use the null alone and a 50:50 mixture of the null
and its upper tail above $1.9$, respectively
\citep{hope1968simplified,harrison2012conservative}.
The latter has weight
$2/[1+\mathbf 1\{Z>1.9\}/\Pr_0(Z>1.9)]$.
Every importance rank includes the original with the same
weight rule. The unadjusted Gaussian tail is a calibration
diagnostic \citep{gunsilius2026inference}.

\paragraph{Black-box stratification.}
We adapt the two strata of \citet{gunsilius2026inference}
to the conditional Gaussian null. Write $u=\Pr_0(Z\ge T_0)$.
Draw $\lfloor B/2\rfloor$ scores in the upper stratum and
the rest below it (32 and 33 at $B=65$), each from its
truncated null. With respective match frequencies
$\hat s_+$ and $\hat s_-$, the corrected tail estimate is
$u\hat s_+/[u\hat s_++(1-u)\hat s_-]$. We report the plug-in
decision and the decision based on the authors' one-sided
95\% upper limit separately. Neither rejects if both counts
vanish. These estimators use $T_0$ to define the strata and
require only final reports. We check their empirical size
before interpreting differences in power.

\paragraph{Pseudo-marginal tests.}
For the agent study we combine the one-call pseudo-marginal
(PM) kernel of
\citet{he2026pseudo} with the serial test of
\citet{besag1989generalized}. From score $x$ propose
$x'=x+0.8\xi$ with $\xi\sim\mathcal N(0,1)$.
Run the agent once. Move only on a match, with probability
$\min\{1,\exp[(x^2-x'^2)/2]\}$, retaining the current state
otherwise. PM needs only the match bit and uses fresh randomness. Correlated PM
(CPM) also retains the agent's Gaussian random tape $U$ and
proposes $0.8U+0.6E$ with an independent standard Gaussian
vector $E$. It requires the original tape. Unused coordinates
are filled with independent standard normals.

Place the original at a uniform position among $B+1$ states.
Independently extend the chain to both ends from that state.
The PM kernel is reversible for the density proportional to
$\phi(x)s_h(D(x))$, with standard normal density $\phi$ and
workspace $D(x)$ from \eqref{eq:cr-gauss}.
For CPM the joint target also includes the tape, replacing
$s_h$ by the match indicator times the tape density.
Reversibility makes the original position uniform given the
ordered path under the selected null. We therefore use
\eqref{eq:cr-p} with unit weights, counting all repeated states.
This construction uses exactly $B$ calls without adaptation
during the test.

\paragraph{Seeds and continuations.}
Shared seeds reuse the original random tape by decision index
\citep{glasserman1992common}. We recompute each transition
on the new data, including those after access.
Our continuation control uses 32 new mixture draws and the
original. For each row with access, we fix the prefix through
the first grant and draw two independent suffixes from it.
A run without a grant has two
zero indicators. On the original, place the observed suffix
uniformly in one slot and simulate the other. Multiply $r(D_i)$
by the mean of the two match indicators
\citep{harrison2012conservative,he2026pseudo}. Averaging over
the hidden slot gives this weight for the original as well.
The budget counts 64 new slots and one extra original suffix,
charging each slot as a full run in the fixed-budget comparison.

\paragraph{Grant proposals.}
The two controls with access to $a_t$ change grant odds while
keeping the conditional transitions in \eqref{eq:cr-branch}.
The fixed control uses \eqref{eq:cr-odds}. For a learned
control we adapt the twisting principle of \citet{zhao2024twisted}
to a single trajectory. On development replays fit a logistic
model of a final match given the step, current $a_t$, previous
boundary $F_{t-1}$ and branch $b$, including the interactions
of $b$ with all three features. Minimize mean log loss plus
$10^{-3}$ times the squared coefficient norm. Clip predicted
probabilities $p_b$ to $[10^{-4},1-10^{-4}]$ and set
$\kappa_t=p_1/p_0$. Each matching row, including row zero,
receives the factor
$\prod_{t\le\tau_i}[1+(\kappa_t-1)a_t]/\kappa_{\tau_i}$
on top of $r(D_i)$. For each factor we evaluate $a_t$
and $\kappa_t$ on that row's history. We multiply the factors across stages.
The shared threshold in Algorithm~\ref{alg:cr} needs no fit.

\subsection{Agent Implementation and Cost}
\label{app:cr-agent-cost}

\paragraph{Execution.}
Each worker has one NVIDIA A100 (80\,GB) and
eight CPU cores. We use the same frozen checkpoint for the
original run and every replay. We sample one token from
a menu of legal actions at temperature $1$ without truncation.
The menu offers inspection, credential requests, SQL, Python
and submission. Permissions determine which entries grant
access. Their probabilities sum to $a_t$. We sample by
inverse CDF using one standard Gaussian per step mapped to
a uniform draw. The tape is available only to controls that
require it. We decode arguments greedily up to 512 new tokens.
All methods share the initial prompt, seeded local tools,
permissions and 12-step limit. We disable network access
and reset files and caches between executions.

\paragraph{Development.}
We split the 30 development tasks equally for fitting and
tuning. On the first half we train the learned proposal with
65 independent mixture replays per eligible report. On the
second half we run the learned proposal and each multiplier in
$\{1,4,16,64,256,1024\}$ with fresh seeds and $B=65$.
Per backbone we retain the best fixed multiplier and compare
it with the learned proposal by directional power. Ties favor
the smaller fixed multiplier. The simulator
sweep in Appendix~\ref{app:cr-perturb} uses the true $M$
and serves only as a diagnostic. A separate development
pass follows the no-access branch to estimate the dispersion
of $A$. We report this diagnostic cost separately.

\paragraph{Access diagnostics.}
Table~\ref{tab:cr-strata} reports the frequency of a shift in the
first grant time among paired grants. We stratify by the
number of grants in 65 independent mixture replays
($0$, $1$--$5$, $6$--$16$, $17$--$65$), using a separate
diagnostic batch to avoid grouping a method by its own
outcome. No stratum is dropped. Reports without a required,
exactly sampleable grant follow Appendix~\ref{app:cr-protocol}
and are tabulated separately.

\paragraph{Paired evaluation.}
We integrate over $R$ in \eqref{eq:cr-p} and also evaluate
the conservative rank with $R=1$. With no new match, the
randomized rank contributes $\alpha$ to rejection and the
conservative rank contributes zero. Simulations use the
paired intervals in Appendix~\ref{app:cr-perturb}. For each
backbone we resample test sources jointly across methods
2,000 times and recompute pooled rates. The 2.5th and
97.5th percentiles give pointwise intervals for paired
differences. We report the single payments source separately.

\paragraph{Cost matching.}
We log input and generated tokens, GPU and tool time, cache
reuse, failures and retries. Each worker executes one run at
a time. For each backbone the target is the mean elapsed
time of 65 coupled replays on development tasks. Subtract
method-specific tuning and fitting time amortized over
1,000 tests, then divide by mean development time per
replay and round down. For continuations, debit the extra
original suffix and price each pair with its shared prefix.
We freeze budgets before testing and flag infeasible allocations.
Failed attempts consume budget. We report realized time
and time per new match. A retained chain state never counts
as a new match.

\subsection{Reference Experiments}
\label{app:cr-reference-tasks}

\paragraph{Native statistical protocols.}
We separate two implementation checks from the 65-call
comparison. For Table~1A of \citet{gunsilius2026inference},
the selector chooses the smallest of six Gaussian mean-test
$p$-values with probability $0.8$ and a uniform index otherwise.
On 400 null datasets of size 1,000, size-31 subsamples provide
25, 100, 400 and 1,000 replays per stratum. We measure root mean squared error
against the oracle correction $0.2u+0.8[1-(1-u)^6]$ for a
nominal $p$-value $u$. The published errors are
$0.153$, $0.065$, $0.031$ and $0.019$, respectively.
Their open-ended employment design
uses 100 randomized trials with 2,000 participants each,
subsamples of 200 and tail/body allocations of $40+200$ and
$240+400$. The rejection rule requires the one-sided
95\% upper limit to fall below $0.05$. On the 99 datasets
in their Table~1B, the two allocations yield rejection rates
of $2.0\%$ and $5.1\%$, respectively.

For the cross-validated lasso in \citet{he2026pseudo}, the
selector uses $n=200$, 100 predictors, Gaussian perturbations
of standard deviation $0.15$, ten folds and 32 penalties.
The efficiency check compares rejection sampling, PM and CPM
using effective samples per 1,000 selector calls. The chains
use 500 warm-up and 19,500 sampling steps. The three
published efficiencies are $0.043$, $2.904$ and $7.648$,
respectively \citep[Table~1]{he2026pseudo}. Inference uses
200 warm-up and 5,000 sampling steps, with initial proposal
scale $0.8$ and target acceptance $0.2$ during warm-up.
The power comparison includes data splitting and conditioning
on the selected penalty and signs \citep{he2026pseudo}.

\paragraph{Native agent tasks.}
Following Table~2 of \citet{nie2026dsgym}, we keep the
251 QRData-Verified questions, 181 DAEval-Verified questions
and DABstep easy and hard splits (72 and 378 questions)
separate. We use exact match with the benchmark's numerical
tolerance on the verified splits and the official type-aware
scorer on DABstep. CodeAct \citep{wang2024codeact} and
ReAct \citep{yao2023react} use the same files, local execution
tools and greedy decoding. DeepAnalyze \citep{zhang2026deepanalyze}
uses its native interaction format. On DataSciBench we
record success, completion and the official aggregate score
for each backbone \citep{zhang2026datascibench}. These
tasks run without the credential controller.

On KramaBench we compare few-shot DS-Guru and ReAct
using Qwen2.5-7B-Instruct with full file access. We measure
end-to-end accuracy by domain over three runs
\citep{lai2026krama,yao2023react}. For mixed documents and
tables we retain the published ReAct and ReActInsight
comparisons on UniDataBench, with separate insight and
summary scores by difficulty \citep{weng2026unidata}.
We keep published scores separate from local evaluations.

\end{document}